\documentclass[11pt]{article}

\usepackage{iclr2026_conference}
\usepackage{xcolor}
\usepackage{fontspec}
\usepackage{microtype}
\usepackage{graphicx}
\usepackage{subcaption}
\usepackage{float}
\usepackage{booktabs}
\usepackage{multirow}
\usepackage{makecell}
\usepackage{threeparttable}
\usepackage{tabularx}
\usepackage{tcolorbox}
\tcbuselibrary{breakable,skins}
\usepackage{longtable}
\usepackage{array}
\usepackage{amsmath}
\usepackage{amssymb}
\usepackage{mathtools}
\usepackage{xspace}
\usepackage{colortbl}
\usepackage{enumitem}
\usepackage{url}
\usepackage{xurl}
\usepackage{etoolbox}
\usepackage[colorlinks=true,allcolors=blue!45!black]{hyperref}
\usepackage[capitalise,noabbrev]{cleveref}

\definecolor{rdeblue}{HTML}{315C9B}
\definecolor{rdegreen}{HTML}{207A4A}
\definecolor{rdegray}{HTML}{666666}
\definecolor{rdered}{HTML}{B42318}
\definecolor{rdeamber}{HTML}{C27803}
\definecolor{rdegroupbg}{HTML}{F2F4F8}
\definecolor{counttagbg}{HTML}{E8F0F5}
\definecolor{counttagfg}{HTML}{355A6B}
\definecolor{ratetagbg}{HTML}{E8F2ED}
\definecolor{ratetagfg}{HTML}{426B5D}
\definecolor{stattagbg}{HTML}{F6EEE4}
\definecolor{stattagfg}{HTML}{805E3F}
\definecolor{abstractpurple}{HTML}{6243A5}
\definecolor{titleink}{HTML}{1F2328}
\definecolor{titleaccent}{HTML}{D1432A}

\newfontfamily\titlebrandfont{texgyreadventor-bold.otf}
\newfontfamily\titlesubfont{Cabin-Bold.otf}

\renewenvironment{abstract}{%
  \begin{tcolorbox}[
    colback=white,
    colframe=abstractpurple,
    boxrule=0.85pt,
    arc=2.5mm,
    outer arc=2.5mm,
    left=4.5mm,
    right=4.5mm,
    top=2.0mm,
    bottom=2.5mm,
    before skip=0.02in,
    after skip=0.8ex,
    fontupper=\small
  ]%
  \begin{center}
    \normalsize\bfseries\color{abstractpurple} Abstract
  \end{center}
  \vspace{-0.8ex}
  \color{black}\setlength{\parskip}{0.4em}\noindent\ignorespaces
}{%
  \end{tcolorbox}%
}

\crefname{section}{Section}{Sections}
\crefname{figure}{Figure}{Figures}
\crefname{table}{Table}{Tables}
\crefname{appendix}{Appendix}{Appendices}

\newcommand{\rde}{\textsc{Robot Daily Exam}\xspace}
\newcommand{\rdeshort}{\textsc{RDE}\xspace}

\newcommand{\papertitle}{%
  {\titlebrandfont\fontsize{19.5pt}{23pt}\selectfont%
    \raisebox{-0.17em}{\includegraphics[height=1.18em]{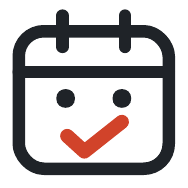}}\hspace{0.34em}%
    \textcolor{titleink}{Robot Daily}\hspace{0.24em}\textcolor{titleaccent}{Exam}\textcolor{titleink}{:}}\\[0.32em]%
  {\titlesubfont\fontsize{13.4pt}{17pt}\selectfont\textcolor{titleink}{Benchmarking Self-Improving Robot-Use Agents in Daily Work}}%
}

\title{\centering\papertitle}

\makeatletter
\patchcmd{\@maketitle}
  {{\LARGE\sc \@title\par}}
  {\vspace*{-0.95cm}{\@title\par}\vspace{0.18cm}}
  {}{\PackageWarning{paper_info}{Could not adjust title spacing}}
\makeatother

\newcommand{\authornotetext}{%
  \begingroup
  \renewcommand{\thefootnote}{\textdagger}%
  \footnotetext[1]{Equal contribution.}%
  \renewcommand{\thefootnote}{*}%
  \footnotetext[1]{Corresponding author.}%
  \endgroup
}

\author{%
  \begin{minipage}{0.96\textwidth}
    \centering
    Jiaji Deng\textsuperscript{1,\textdagger},
    Hao Chen\textsuperscript{2,\textdagger},
    Yue Wu\textsuperscript{1,3,\textdagger},
    Zhaoyang Liu\textsuperscript{1,*},
    Bolin Ding\textsuperscript{1}\\[0.55em]
    \textnormal{%
      \textsuperscript{1}\hspace{0.15em}\raisebox{-0.18em}{\includegraphics[height=1.10em]{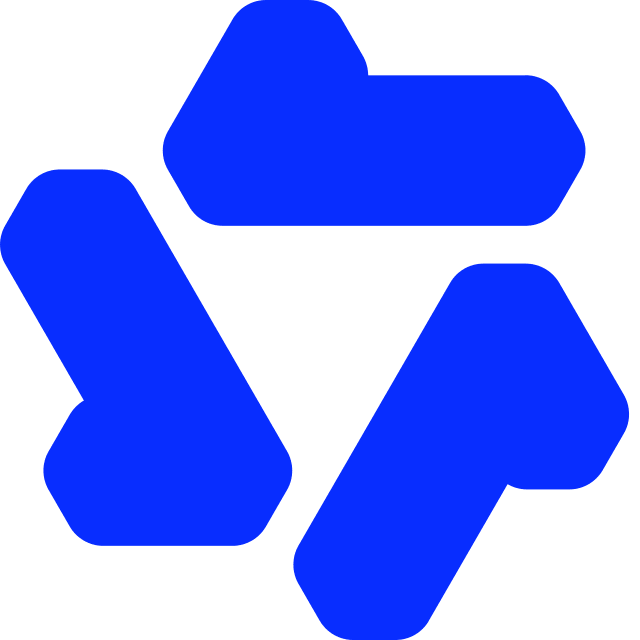}}\hspace{0.28em}\textit{Alibaba Token Foundry}\quad
      \textsuperscript{2}\hspace{0.15em}\raisebox{-0.16em}{\includegraphics[height=1.08em]{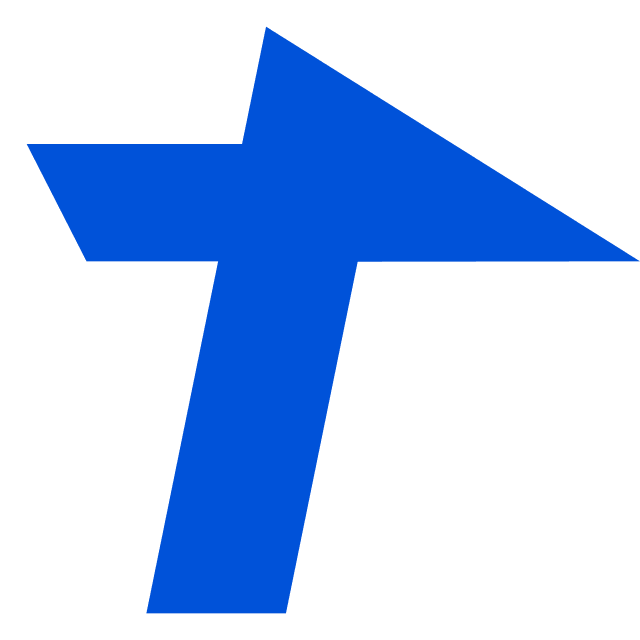}}\hspace{0.24em}\textit{Tencent}\quad
      \textsuperscript{3}\hspace{0.15em}\raisebox{-0.22em}{\includegraphics[height=1.24em]{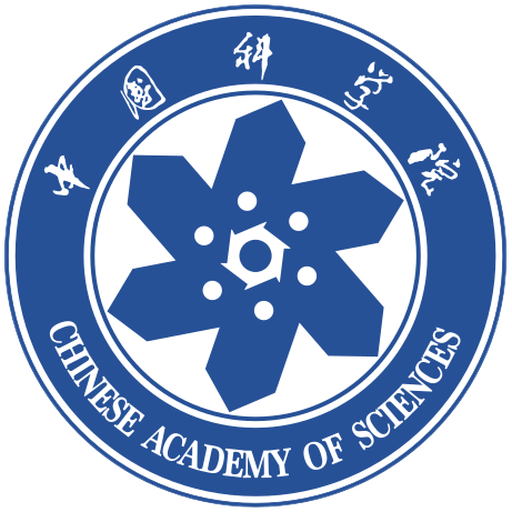}}\hspace{0.26em}\textit{UCAS}%
    }
  \end{minipage}
}

\newcommand{\gainbadge}[1]{%
  \begingroup
  \setlength{\fboxsep}{1.5pt}%
  \colorbox{rdegreen!16}{\textcolor{rdegreen!85!black}{\scriptsize\bfseries +#1}}%
  \endgroup
}
\newcommand{\dropbadge}[1]{%
  \begingroup
  \setlength{\fboxsep}{1.5pt}%
  \colorbox{rdered!14}{\textcolor{rdered!90!black}{\scriptsize\bfseries #1}}%
  \endgroup
}

\newcommand{\cmark}{\textcolor{rdegreen}{\textbf{\checkmark}}}
\newcommand{\xmark}{\textcolor{rdegray}{\textbf{--}}}

\iclrfinalcopy{}

\begin{document}

\maketitle
\authornotetext
\vspace{-1.2em}
\lhead{\raisebox{-0.12em}{\includegraphics[height=1.22em]{figures/icons/models/qwen-color.png}}}
\rhead{}

\begin{abstract}
Large language models (LLMs) are increasingly deployed as robot-use agents that directly control physical robots. However, most existing embodied benchmarks evaluate only isolated tasks, neglecting continual human interaction, persistent physical state, and cross-day self-improvement.

To address this gap, we introduce \rde (\rdeshort), a benchmark in which an agent works 10 consecutive workdays in each of six realistic workplaces: Home, Office, Hospital, Library, Restaurant, and Supermarket. Each workplace includes a stateful user simulator that models daily routines and human--robot collaboration. Agents must operate continuously across workdays and distill interactive feedback into reusable workspace notes and control code, which tests their ability to self-improve in physical environments.

We evaluate frontier multimodal large language models (MLLMs) using the same Codex harness. Our main findings are threefold: (1)~In the low-level motor-only (\texttt{motors}) mode, \texttt{GPT-6.2 Astra} (\textbf{31.7\%}) and \texttt{GPT-6.2 Sol} (\textbf{31.5\%}) substantially outperform all other models (0.3\%--6.6\%), and the top five models all achieve positive cross-day gains ($+$1.9\%--6.1\%). (2)~Cross-day memory yields consistent improvements across model tiers ($+$13.2\%); keeping workplace constraints as hidden context lowers Day~1 scores relative to upfront disclosure, but interactive feedback drives richer workspace accumulation, and hidden context overtakes disclosed context on Days~6--10. (3)~Using the user simulator as a verifier closely tracks physical verification in overall model rankings, yet systematically overestimates subtask completion, underscoring the need to decouple dialogue feedback from physical verification.

\vspace{0.45em}
\noindent{\footnotesize\renewcommand{\UrlFont}{\footnotesize\ttfamily}%
\begin{tabularx}{\linewidth}{@{}l@{\hspace{0.55em}}X@{}}
  \raisebox{-0.18em}{\includegraphics[height=1.05em]{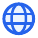}}\hspace{0.32em}\textbf{Project Page:} & \href{https://www.robot-daily-exam.com}{{\UrlFont www.robot-daily-exam.com}} \\[0.18em]
  \raisebox{-0.18em}{\includegraphics[height=1.05em]{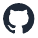}}\hspace{0.32em}\textbf{Repository:} & \url{https://github.com/tapeo-ai/robot-daily-exam} \\[0.18em]
  \raisebox{-0.18em}{\includegraphics[height=1.05em]{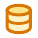}}\hspace{0.32em}\textbf{Dataset:} & \url{https://hub.harborframework.com/orgs/robot-daily-exam}
\end{tabularx}}
\end{abstract}

\begin{figure}[!t]
  \centering
  \captionsetup{font=footnotesize,skip=5pt}
  \includegraphics[width=\textwidth]{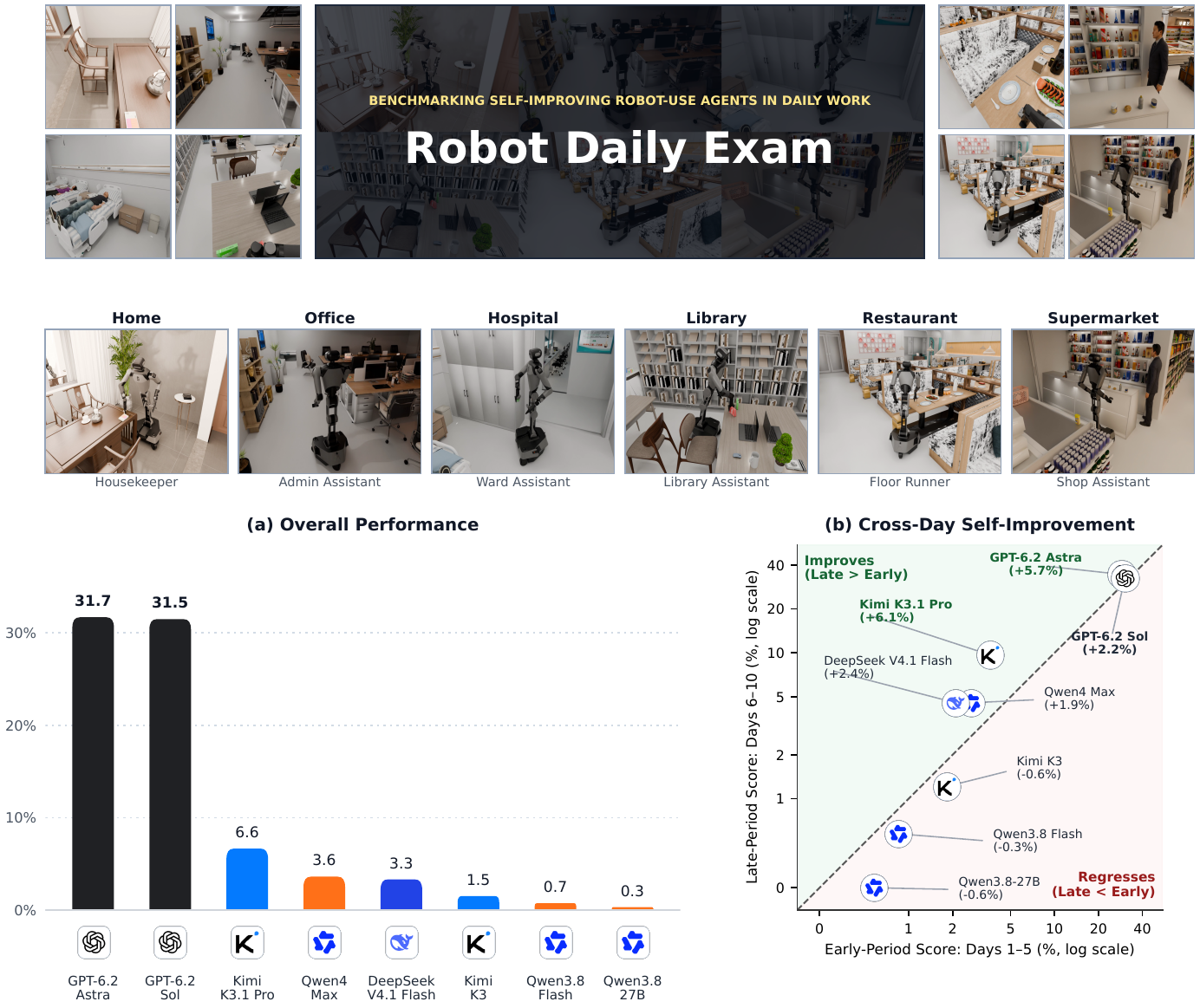}
  \caption{\textbf{Overview of \rde and headline \texttt{motors} performance.}
  \emph{Top \& Middle:} The six 3D workplaces (\emph{Home}, \emph{Office}, \emph{Hospital}, \emph{Library}, \emph{Restaurant}, and \emph{Supermarket}), where a dual-arm mobile robot (Galaxea R1 Pro) handles 10 asynchronous subtasks per day alongside simulated users, with workplace constraints kept as hidden context.
  \emph{Bottom:} (a)~Overall 10-day physical scores of the eight models under \texttt{motors}, led by \texttt{GPT-6.2 Astra} (31.7\%) and \texttt{GPT-6.2 Sol} (31.5\%). (b)~Early-period (Days~1--5) vs.\ late-period (Days~6--10) scores relative to the no-gain diagonal, showing positive cross-day improvement among the top five models.}%
  \label{fig:overview-teaser}
\end{figure}

\section{Introduction}
\label{sec:intro}

Robot-use agents, in which large language models (LLMs) control robots directly~\citep{codeaspolicies2023,capx2026,efe2026,robotworld2026,roboarcade2026,robowild2026,rle2026}, have emerged as an alternative to end-to-end vision-language-action policies. Rather than fine-tuning weights for specific tasks, these agents process live visual observations and iteratively write and debug control code for autonomous navigation and manipulation.

\begin{figure}[!tbp]
  \centering
  \captionsetup{font=footnotesize,skip=5pt}
  \includegraphics[width=\textwidth]{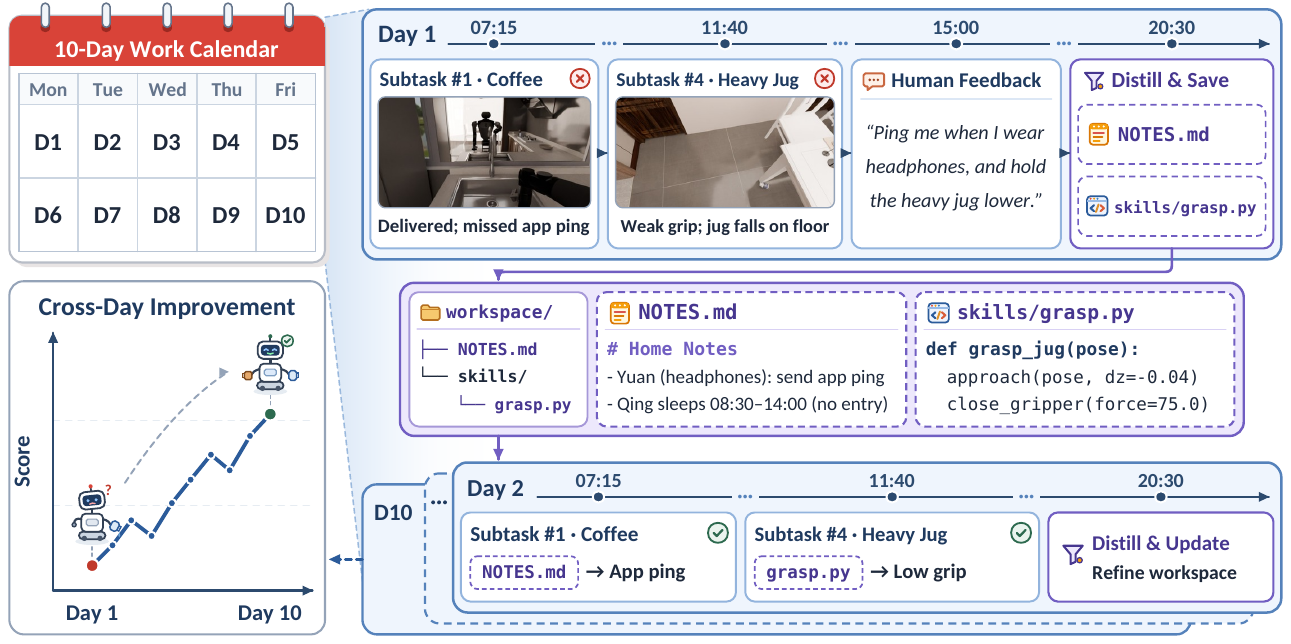}
  \caption{\textbf{Continuous workday and cross-day self-improvement in \rde.}
  \emph{Left:} Ten-workday calendar and schematic cross-day improvement trajectory.
  \emph{Right:} Within each workday, 10 asynchronous subtasks share continuous physical state without resets. Situated human feedback is distilled into persistent workspace files (\texttt{NOTES.md} and \texttt{skills/grasp.py}) that survive overnight scene and chat resets to guide subsequent workdays.}%
  \label{fig:day-rsi-schematic}
\end{figure}

However, most existing embodied benchmarks evaluate only a single isolated task per run, whether they target low-level policies, as in RoboDojo~\citep{robodojo2026} and BEHAVIOR-1K~\citep{behavior1k2023}, or coding agents, as in Embodied First Exam~\citep{efe2026}, CaP-X~\citep{capx2026}, RobotWorld~\citep{robotworld2026}, and RoboARCade~\citep{roboarcade2026}. By resetting the scene between tasks and omitting interactive human feedback, they leave a wide gap between benchmark evaluation and real-world deployment. When a robot goes to work in a home, office, or hospital, it faces three core challenges simultaneously (Figure~\ref{fig:day-rsi-schematic}):

\begin{itemize}[leftmargin=1.4em, itemsep=0.25em]
  \item \textbf{Reset-free physical state.} Over the course of a workday, multiple subtasks unfold in the same environment without resets. Any item dropped, broken, or misplaced during an earlier subtask stays that way, affecting later subtasks and drawing immediate reactions from nearby people.
  \item \textbf{Human interaction and hidden context.} People in real workplaces follow independent schedules, issue asynchronous subtasks on the fly, and move objects around on their own. At the same time, many workplace rules and constraints are omitted from task prompts as hidden context, which the agent must gradually uncover and adapt to through interaction with humans and the environment.
  \item \textbf{Cross-day self-improvement.} A newly deployed robot can neither learn every detail of a workplace on Day~1 nor write robust control scripts on its first attempt. Practical deployment capability depends on whether an agent can turn environmental feedback across consecutive workdays into persistent workspace notes and reusable control code for continual improvement.
\end{itemize}

To this end, we introduce \rde (\rdeshort; Figure~\ref{fig:overview-teaser}), a benchmark for evaluating robot-use agents over consecutive workdays. \rdeshort spans six realistic workplaces (Home, Office, Hospital, Library, Restaurant, and Supermarket), incorporates a stateful user simulator to support ongoing human--robot interaction, and embeds 42 hidden context items (Section~\ref{sec:design}). All official scores are computed from ground-truth physical state by an isolated physical verifier.

\rdeshort also provides a 10-workday evaluation protocol and two control modes: low-level motor-only control (\texttt{motors}) and high-level navigation and pose control (\texttt{nav}). We evaluate eight frontier multimodal large language models (MLLMs) under both modes. Our main contributions and findings are as follows:

\begin{enumerate}[leftmargin=1.5em, itemsep=0.25em]
  \item \textbf{A multi-day benchmark for self-improving robot-use agents.} To our knowledge, \rdeshort is the first benchmark to combine low-level physical control with consecutive workdays, reset-free daily state, stateful user interaction, and hidden workplace constraints, with every grading unit verified solvable by an oracle reference.
  \item \textbf{Sharp capability gaps and emerging cross-day self-improvement.} Across frontier MLLMs run in the same Codex harness, only the top two models achieve substantial performance in raw \texttt{motors} control, while leading models steadily improve over consecutive workdays. Along the performance--cost frontier, \texttt{GPT-6.2 Sol} closely approaches \texttt{GPT-6.2 Astra} at under half the daily API cost, and \texttt{DeepSeek V4.1 Flash} anchors the low-cost end.
  \item \textbf{Cross-day memory and interactive discovery outperform static disclosure.} Keeping the workspace across days rather than resetting it every night improves mean scores across model tiers (\texttt{GPT-6.2 Astra}: $+$2.7\%; \texttt{DeepSeek V4.1 Flash}: $+$13.2\%). In our context-disclosure ablation, upfront disclosure gives a Day~1 cold-start advantage, but the default hidden-context setting catches up with and surpasses it on Days~6--10 through feedback-driven note-taking and script refinement.
  \item \textbf{User simulators overestimate completion as verifiers.} Although completion judgments from the stateful user simulator closely track physical verification in model-level rankings ($r = 0.998$), they are systematically inflated across individual workdays, especially for stronger models. Dialogue feedback is therefore valuable as a learning signal, but cannot replace physical verification.
\end{enumerate}

\section{Related Work}
\label{sec:related}

\begin{table}[!tbp]
  \centering
  \caption{\textbf{\rde vs.\ representative embodied and robot benchmarks.} \emph{Control} lists the command levels a benchmark exposes: \emph{Skill} (semantic primitives such as pick or open), \emph{Pose} (end-effector or navigation targets executed by a planner or inverse kinematics solver), and \emph{Joint} (joint targets and base velocities). \emph{Evaluation Unit}: tasks are scored in isolation (\emph{Single task}) or in a sequence across which experience carries over (\emph{Task sequence}). \cmark: supported; \xmark: not supported.}%
  \label{tab:benchmark-comparison}
  \footnotesize
  \setlength{\tabcolsep}{6.0pt}
  \renewcommand{\arraystretch}{1.22}
  \resizebox{\linewidth}{!}{%
  \begin{tabular}{@{}lrllccc@{}}
    \toprule
    \textbf{Benchmark} & \textbf{Tasks} & \textbf{Control} & \textbf{Evaluation Unit} &
    \makecell{\textbf{Simulated}\\\textbf{Users}} & \makecell{\textbf{Hidden}\\\textbf{Context}} & \makecell{\textbf{Self-}\\\textbf{Improvement}} \\
    \midrule
    HA-Desire~\citep{hadesire2026} & 24 & Skill & Task sequence & \cmark & \cmark & \cmark \\
    EmbodiedCLBench~\citep{embodiedclbench2026} & 268 & Skill & Task sequence & \xmark & \xmark & \cmark \\
    RoboDojo~\citep{robodojo2026} & 60 & Pose, Joint & Single task & \xmark & \xmark & \xmark \\
    CaP-X~\citep{capx2026} & 187 & Skill, Pose & Single task & \xmark & \xmark & \xmark \\
    RobotWorld~\citep{robotworld2026} & 84 & Pose, Joint & Single task & \xmark & \xmark & \xmark \\
    RoboARCade~\citep{roboarcade2026} & 22 & Pose & Single task & \xmark & \xmark & \cmark \\
    Embodied First Exam~\citep{efe2026} & 1,156 & Pose, Joint & Single task & \xmark & \xmark & \xmark \\
    RoboWild~\citep{robowild2026} & 341 & Pose, Joint & Single task & \xmark & \xmark & \xmark \\
    Robots\textquotesingle{} Last Exam~\citep{rle2026} & 16 & Pose & Single task & \xmark & \xmark & \xmark \\
    \midrule
    \rowcolor{rdeblue!7}
    \textbf{\rde (Ours)} & \textbf{60} & \textbf{Pose, Joint} & \textbf{Task sequence} & \cmark & \cmark & \cmark \\
    \bottomrule
  \end{tabular}}
\end{table}

\paragraph{Embodied AI and robot-use agent benchmarks.}
Embodied benchmarks such as ALFRED~\citep{alfred2020}, TEACh~\citep{teach2022}, BEHAVIOR-1K~\citep{behavior1k2023}, RoboDojo~\citep{robodojo2026}, EmbodiedBench~\citep{embodiedbench2025}, and Embodied Agent Interface~\citep{eai2024} primarily evaluate policy models or multimodal high-level planners on single tasks within fixed action spaces; EmbodiedBench further reports that models do well at high-level planning but struggle with low-level manipulation. Housekeep~\citep{housekeep2022}, TidyBot~\citep{tidybot2023}, HA-Desire~\citep{hadesire2026}, and RobotValues~\citep{robotvalues2026} examine user rearrangement preferences and behavioral norms. More recently, robot-use agent benchmarks task general-purpose LLMs with writing control code directly for physical tasks, including single-task evaluations such as Embodied First Exam~\citep{efe2026}, tiered control-primitive comparisons in CaP-X~\citep{capx2026}, cross-embodiment and complex-scene generalization in RobotWorld~\citep{robotworld2026}, RoboARCade~\citep{roboarcade2026}, and RoboWild~\citep{robowild2026}, and workflow execution in Robots' Last Exam~\citep{rle2026}. Overall, these benchmarks evaluate isolated tasks or single workflows and reset the scene after each one, with little focus on multi-day human--robot workplace routines (Table~\ref{tab:benchmark-comparison}).

\paragraph{User simulators for interactive evaluation.}
In digital-agent benchmarks, TheAgentCompany~\citep{theagentcompany2025} and Cowork-Gym~\citep{coworkgym2026} introduce interactive workplace environments with simulated users. Meanwhile, recent audits~\citep{lostinsimulation2026,userproxybench2026,realusersim2026} show that unconstrained LLM user simulators are sensitive to backbone choice and prone to persona drift or premature information leakage. These findings argue for stateful user modeling and for keeping evaluation separate from dialogue-based judgments, a combination that remains largely unexplored in 3D robotic settings.

\paragraph{Agent memory and self-improvement.}
Reflexion~\citep{reflexion2023} and Voyager~\citep{voyager2024} introduced verbal reflection and executable skill libraries, respectively. Subsequent benchmarks and memory frameworks~\citep{findingdory2025,memento2025,evomemory2025,evomembench2026,embodiedclbench2026,reme2025,servelearnbench2026} highlight a persistent gap between static retrieval and procedural memory during action, as well as regressions when agents adapt to new rules. Parallel efforts explore non-parametric self-improvement and self-modifying agents~\citep{agentevolver2025,dgm2026,sica2025} alongside calls for rigorous multi-round auditing~\citep{rsiaudit2026}. However, systematic benchmarks evaluating continual experience accumulation and code evolution over multi-day physical tasks remain scarce.

\section{Benchmark Design}
\label{sec:design}

\subsection{Environment Overview}
\label{sec:venues-context}

To test robot-use agents in diverse environments shared by humans and robots, \rde provides six realistic 3D workplaces: Home, Office, Hospital, Library, Restaurant, and Supermarket. All scenes, characters, objects, and robot models are built and adapted from open-source 3D assets, primarily GRScenes~\citep{grutopia2024}, InteriorAgent~\citep{interioragent2025}, Microsoft Rocketbox~\citep{rocketbox2020}, Google Scanned Objects~\citep{gso2022}, YCB~\citep{ycb2015}, Poly Haven, BEHAVIOR-1K~\citep{behavior1k2023}, and MuJoCo Menagerie~\citep{mujocomenagerie2022} (see the open-source repository for the full asset list and licenses). Each workplace divides a day into 3--5 consecutive periods following its operating rhythm and issues 10 asynchronous subtasks (Table~\ref{tab:venue-statistics}). All evaluations in this paper use the omnidirectional dual-arm mobile robot Galaxea R1 Pro; the same control interface also supports Dexmate Vega-1, Unitree G1, Mobile ALOHA, and Franka Mobile, covering five robot embodiments in total.

\begin{table}[!tbp]
  \centering
  \caption{\textbf{\rde benchmark statistics across the six 3D workplaces.} Each workplace schedules 10 asynchronous subtasks per day across 10 consecutive workdays on Galaxea R1 Pro. Hidden context items span three disclosure levels (\emph{Exp}: explicit when asked, \emph{Vag}: vague hint, \emph{Imp}: implicit physical property). \emph{User Moves} counts daily scheduled object relocations executed by the user simulator.}%
  \label{tab:venue-statistics}
  \scriptsize
  \setlength{\tabcolsep}{4.0pt}
  \renewcommand{\arraystretch}{1.20}
  \resizebox{\linewidth}{!}{%
  \begin{tabular}{@{}llcccccccc@{}}
    \toprule
    \textbf{Workplace} &
    \textbf{Robot Role} &
    \textbf{Periods} &
    \makecell{\textbf{Agent Time}\\\textbf{Budget (min/day)}} &
    \textbf{Users} &
    \textbf{Items} &
    \makecell{\textbf{Grading}\\\textbf{Units}} &
    \makecell{\textbf{Hidden}\\\textbf{Context}} &
    \makecell{\textbf{Disclosure}\\\textbf{(Exp/Vag/Imp)}} &
    \makecell{\textbf{User}\\\textbf{Moves}} \\
    \midrule
    Home & Housekeeper & 4 & 120 & 2 & 10 & 11 & 7 & 6 / 1 / 0 & 0 \\
    Office & Admin Assistant & 4 & 120 & 4 & 10 & 11 & 7 & 4 / 2 / 1 & 12 \\
    Hospital & Ward Assistant & 4 & 120 & 7 & 11 & 10 & 7 & 5 / 1 / 1 & 0 \\
    Library & Library Assistant & 4 & 120 & 3 & 7 & 12 & 6 & 3 / 3 / 0 & 3 \\
    Restaurant & Floor Runner & 5 & 120 & 4 & 9 & 11 & 8 & 5 / 1 / 2 & 4 \\
    Supermarket & Shop Assistant & 3 & 180 & 4 & 11 & 11 & 7 & 3 / 2 / 2 & 5 \\
    \midrule
    \rowcolor{rdegroupbg}
    \textbf{Total} & \textbf{6 Workplaces} & \textbf{24 periods} & --- & \textbf{24} & \textbf{58} & \textbf{66} & \textbf{42} & \textbf{26 / 10 / 6} & \textbf{24} \\
    \bottomrule
  \end{tabular}}
  \vspace{1.2427em}
  \begin{minipage}{\linewidth}
    \footnotesize\emph{Note:} Each period provides 1,200\,s of robot time. The daily agent time budget covers thinking and coding and excludes simulation and rendering. Home and Hospital contain no scheduled object relocations, while simulated users still move across rooms according to their schedules.
  \end{minipage}
\end{table}

\paragraph{Hidden context.}
In real workplaces, many critical constraints are never spelled out in task instructions. \rde embeds 42 hidden context items across the six workplaces, grouped into five categories (see Table~\ref{tab:app-venue-examples} in Appendix~\ref{app:venues-detail} for workplace-specific examples):
\begin{itemize}[leftmargin=1.4em, itemsep=0.2em]
  \item \textbf{Personal Preferences (17\%):} Individual habits regarding fixed object placement or areas to avoid.
  \item \textbf{Temporal Routines (14\%):} Schedules and routing constraints that activate dynamically by time of day, day of the week, or peak traffic.
  \item \textbf{Physical Properties (26\%):} Physical handling requirements involving fragility, weight, surface friction, or temperature control.
  \item \textbf{Collaboration Workflows (17\%):} Required communication, verification, or check-in steps before or after delivery.
  \item \textbf{Spatial Norms (26\%):} Workplace and public-space etiquette, quiet zones, and safety boundaries.
\end{itemize}

We further assign each hidden context item one of three \textbf{disclosure levels}: most can be stated clearly by the relevant simulated user when asked (\emph{Explicit}); for some, simulated users give only vague hints or partial clues (\emph{Vague}); and a small set of physical object properties cannot be learned verbally in advance (\emph{Implicit}). Table~\ref{tab:venue-statistics} gives the breakdown. This tiered discoverability requires agents to uncover hidden context progressively through sustained physical and human interaction.

\subsection{User Simulation}
\label{sec:user-simulator}

Figure~\ref{fig:system-simulator} illustrates the overall system architecture and user-simulator loop of \rde. To avoid the distortions of static environments or unconstrained dialogue simulators, we build a structured, stateful user simulator inside an isolated world container for all 24 simulated users:

\begin{figure}[!tbp]
  \centering
  \captionsetup{font=footnotesize,skip=5pt}
  \includegraphics[width=\textwidth]{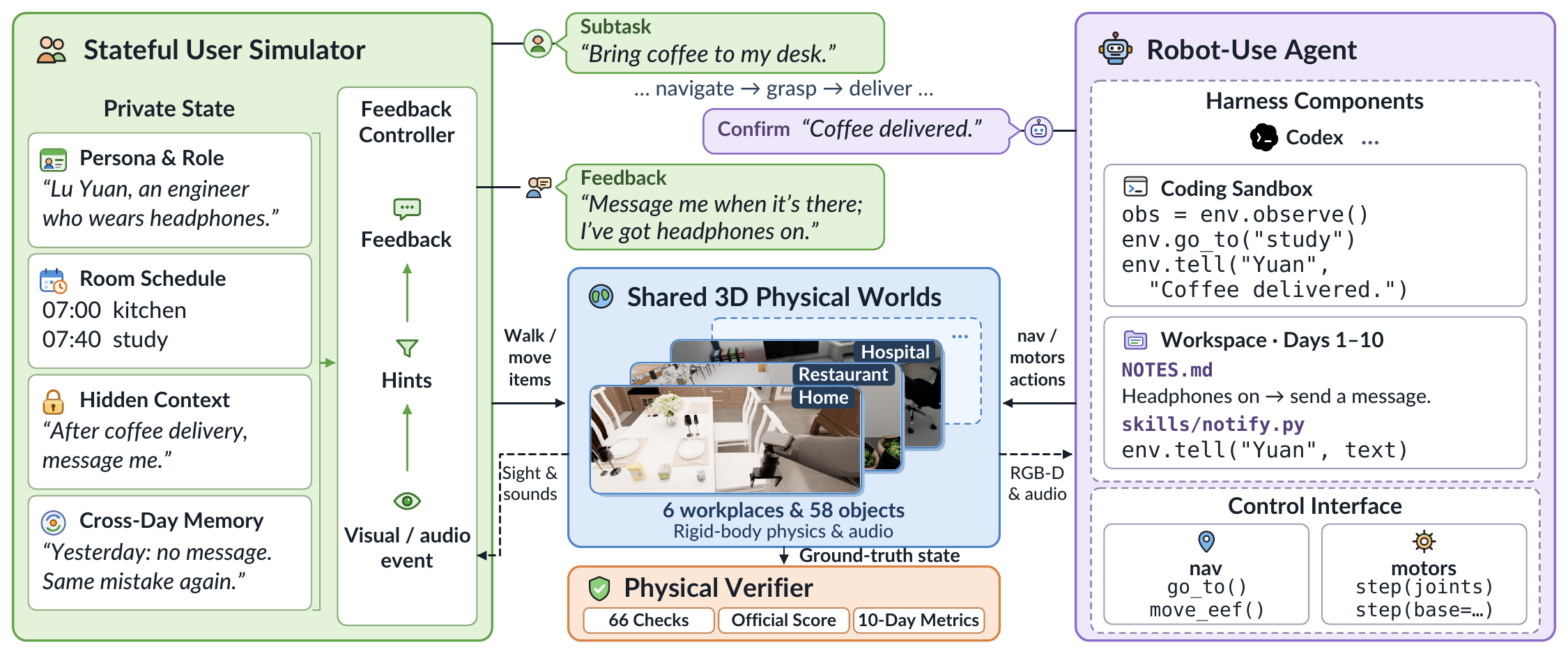}
  \caption{\textbf{System architecture and user-simulator loop of \rde.}
  The stateful user simulator maintains private personas, schedules, hidden context, and cross-day memory to deliver situated feedback and act in shared 3D worlds. The robot-use agent combines its harness (coding sandbox and persistent workspace) with either the \texttt{motors} or \texttt{nav} control interface. Official scores are computed by an isolated physical verifier over the 66 grading units, checked against ground-truth world state and decoupled from dialogue feedback.}%
  \label{fig:system-simulator}
\end{figure}

\begin{enumerate}[leftmargin=1.4em, itemsep=0.25em]
  \item \textbf{Private state.} Each simulated user maintains an individual persona, a period-by-period schedule, private hidden context, and cross-day memory. Users strictly observe their own knowledge boundaries, sharing only details tied to their role or habits without leaking information belonging to others.
  \item \textbf{Physical interventions.} Simulated users walk between rooms according to their schedules, which creates dynamic occlusions and changes who is present in each room; they also relocate objects at scheduled times (Table~\ref{tab:venue-statistics}), forcing the robot to rely on live visual observations rather than hard-coded static coordinates.
  \item \textbf{Situated feedback.} When a simulated user speaks and how much information they reveal are governed by objective physical state and interaction history, while an underlying LLM (\texttt{DeepSeek V4.1 Flash} by default) renders natural, in-character responses. Specifically, when a simulated user sees or hears an anomaly, a first mistake elicits only a subtle, context-appropriate complaint or redo request; clearer clues are disclosed progressively only if the agent repeats the error or explicitly asks.
  \item \textbf{Decoupled verification.} Verbal sign-offs and completion judgments from simulated users serve strictly as learning signals for same-day correction and cross-day reflection, and never enter official scoring; all final scores are determined by an isolated physical verifier.
\end{enumerate}

\subsection{Control Interfaces}
\label{sec:control-granularity}

In real-world robot deployments, the maturity of underlying localization and motion-control stacks varies widely; evaluating agents solely within heavily abstracted high-level skill spaces often masks real deficits in low-level physical execution. \rde therefore provides two control modes over the same 3D scenes, user simulator, and scoring criteria:

\begin{itemize}[leftmargin=1.4em, itemsep=0.25em]
  \item \textbf{High-level navigation and pose control (\texttt{nav}).} This mode exposes basic localization, obstacle-avoiding base navigation, and end-effector pose control (with realistic execution noise), so that the agent need not handle low-level kinematics. No ground-truth object detectors or one-click pick-and-place primitives are provided: visual object localization, grasp planning, safe handling of slippery or fragile items, and human communication must still be coded entirely by the agent.
  \item \textbf{Low-level motor-only control (\texttt{motors}).} This mode removes all localization, navigation, and end-effector inverse kinematics wrappers. The agent receives only drifting wheel odometry, raw camera feeds, and acoustic events, and drives the robot directly via base velocities, target joint angles, and gripper commands. This mode tests a model's ability to code visual localization, coordinate transforms, and closed-loop motor control from scratch.
\end{itemize}

Full sensor specifications, control API definitions, and noise parameters for both modes are provided in Appendix~\ref{app:api-details} (Table~\ref{tab:app-api}).

\subsection{Cross-Day Self-Improvement}
\label{sec:self-improvement-protocol}

Each evaluation run spans 10 consecutive workdays in the same workplace (Figure~\ref{fig:day-rsi-schematic}), with the same 10 subtasks scheduled every day. Every morning, the physical scene resets and the agent begins a fresh session with no carried-over dialogue history; however, the notes and Python control scripts that the agent saves in its workspace (e.g., \texttt{NOTES.md} and \texttt{skills/grasp.py}), as well as simulated users' memories of the robot's past behavior, persist across days. Alongside the 10-day mean physical score and the subtask completion rate, we track the \textbf{late-period gain} $\Delta_{6\text{-}10} = \bar{S}^{(6:10)} - \bar{S}^{(1:5)}$, the mean score on Days~6--10 minus that on Days~1--5.

\subsection{Verification}
\label{sec:physical-verifier}

The simulation runs on the MuJoCo physics engine with ray-traced rendering, providing multi-view RGB-D observations. The agent sandbox is isolated from both world state and verification. At the end of each workday, the isolated physical verifier evaluates all grading units of the workplace (66 across the six workplaces) directly against ground-truth global physical state, while also logging object drops, breakage events, and user-simulator verification judgments.

\paragraph{Solvability verification.}
To ensure that every subtask is physically solvable, we construct an oracle reference for each of the six workplaces and verify that it completes all of that workplace's grading units (66 in total) within one continuous workday, for a score of 100\%.

\section{Experimental Setup}%
\label{sec:experimental-setup}

We evaluate eight MLLMs on \rde: \texttt{GPT-6.2 Astra}, \texttt{GPT-6.2 Sol}, \texttt{Kimi K3.1 Pro}, \texttt{DeepSeek V4.1 Flash}, \texttt{Qwen4 Max}, \texttt{Kimi K3}, \texttt{Qwen3.8 Flash}, and \texttt{Qwen3.8-27B}. For fair comparison, all models run in the same \textbf{Codex} harness, with its default system prompt and with reasoning effort set to \texttt{high}.

Our experiments comprise a main evaluation and two ablation studies, which share one scoring and cost-accounting procedure:
\begin{itemize}[leftmargin=1.4em, itemsep=1.5pt]
  \item \textbf{Main evaluation:} Each of the eight models runs for 10 consecutive workdays in each of the six workplaces under both control modes (\texttt{motors} and \texttt{nav}).
  \item \textbf{Ablations:} We select two representative models, \texttt{GPT-6.2 Astra} and \texttt{DeepSeek V4.1 Flash}, and conduct two ablations in Restaurant and Supermarket under \texttt{nav}: (i)~cross-day memory, comparing the default setting without workspace resets (\emph{w/ memory}) against resetting the workspace nightly (\emph{w/o memory}); and (ii)~context disclosure, comparing the default hidden setting (\emph{Hidden context}) against upfront disclosure of all verbally expressible information (\emph{Disclosed context}).
  \item \textbf{Scoring and cost accounting:} Across all experiments, \texttt{DeepSeek V4.1 Flash} drives the natural-language responses of the stateful user simulator. Official scores are computed from global physical state by the isolated physical verifier: each workplace score is the 10-day mean, and each model's overall score is the unweighted mean across all six workplaces, reported with 2,000-resample bootstrap 95\% confidence intervals. API costs are calculated in USD from each model's published token pricing.
\end{itemize}

\section{Main Results}%
\label{sec:main-results}

\begin{figure}[!b]
  \centering
  \captionsetup{font=footnotesize,skip=5pt}
  \includegraphics[width=\textwidth]{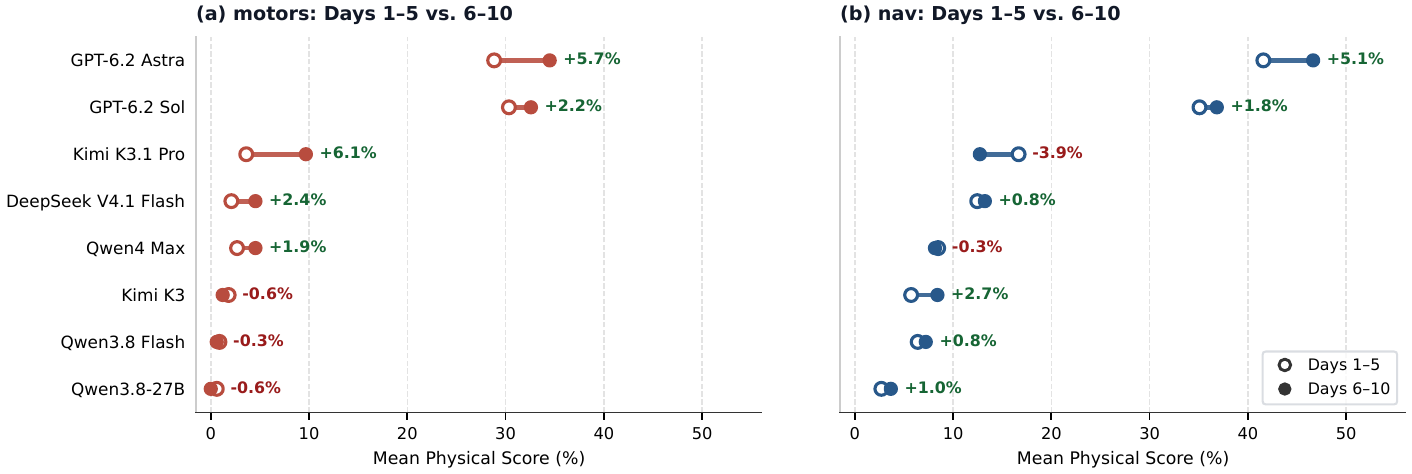}
  \caption{\textbf{Cross-day score evolution across all eight models under both control modes.}
  Early-period (Days~1--5, hollow) vs.\ late-period (Days~6--10, solid) six-workplace overall physical scores annotated with $\Delta_{6\text{-}10}$ under \textbf{(a)} \texttt{motors} and \textbf{(b)} \texttt{nav}.}%
  \label{fig:interface-evolution}
\end{figure}

Table~\ref{tab:main-results} summarizes the performance of all eight MLLMs across both control modes in \rde, and Figure~\ref{fig:interface-evolution} shows each model's progression from the early period (Days~1--5) to the late period (Days~6--10). Because \texttt{motors} directly tests a robot-use agent's end-to-end capability from raw perception to closed-loop motor control, we anchor our analysis on \texttt{motors} and contrast it with \texttt{nav} to examine the impact of control abstraction.

\begin{table}[!t]
  \centering
  \caption{\textbf{Main evaluation results across both control modes (\texttt{motors} and \texttt{nav}).} All models are evaluated using the same \textbf{Codex} harness. Each workplace column reports the 10-day mean physical score (\%). \textbf{Overall (\%)} weights all six workplaces equally and is reported with its bootstrap 95\% confidence interval and late-period gain $\Delta_{6\text{-}10}$ (Days~6--10 minus Days~1--5). An oracle reference achieves 100.0\% across all six workplaces. Best per-column scores within each mode are in \textbf{bold} and second-best are \underline{underlined}.}%
  \label{tab:main-results}
  \scriptsize
  \setlength{\tabcolsep}{3.8pt}
  \renewcommand{\arraystretch}{1.20}
  \resizebox{\linewidth}{!}{%
  \begin{tabular}{@{}l>{\columncolor{rdeblue!10}}ccccccccr@{}}
    \toprule
    \textbf{Model} & \multicolumn{1}{c}{\cellcolor{rdeblue!18}\textbf{Overall (\%)}} & \textbf{Home} & \textbf{Office} & \textbf{Hospital} & \textbf{Library} & \textbf{Restaurant} & \textbf{Supermarket} & \textbf{95\% CI} & \textbf{$\Delta_{6\text{-}10}$ (\%)} \\
    \midrule
    \multicolumn{10}{@{}l}{\rule{0pt}{10pt}\raisebox{-1.5pt}{\textbf{\textit{\texttt{motors} Mode}}}} \\
    GPT-6.2 Astra & \textbf{31.7} & \underline{30.9} & \underline{39.1} & \textbf{16.0} & \textbf{35.8} & \textbf{34.5} & \underline{33.6} & [27.7, 35.9] & \gainbadge{5.7} \\
    GPT-6.2 Sol & \underline{31.5} & \textbf{37.3} & \textbf{42.7} & \underline{6.0} & \underline{19.2} & \underline{32.7} & \textbf{50.9} & [26.8, 36.4] & \gainbadge{2.2} \\
    Kimi K3.1 Pro & 6.6 & 7.3 & 14.5 & 2.0 & 3.3 & 0.0 & 12.7 & [4.5, 9.1] & \gainbadge{6.1} \\
    Qwen4 Max & 3.6 & 0.9 & 18.2 & 0.0 & 1.7 & 0.0 & 0.9 & [1.8, 5.9] & \gainbadge{1.9} \\
    DeepSeek V4.1 Flash & 3.3 & 3.6 & 10.9 & 0.0 & 0.8 & 1.8 & 2.7 & [2.0, 4.8] & \gainbadge{2.4} \\
    Kimi K3 & 1.5 & 1.8 & 6.4 & 0.0 & 0.0 & 0.0 & 0.9 & [0.6, 2.6] & \dropbadge{-0.6} \\
    Qwen3.8 Flash & 0.7 & 0.9 & 2.7 & 0.0 & 0.8 & 0.0 & 0.0 & [0.2, 1.4] & \dropbadge{-0.3} \\
    Qwen3.8-27B & 0.3 & 0.0 & 0.0 & 1.0 & 0.8 & 0.0 & 0.0 & [0.0, 0.8] & \dropbadge{-0.6} \\
    \midrule
    \multicolumn{10}{@{}l}{\rule{0pt}{10pt}\raisebox{-1.5pt}{\textbf{\textit{\texttt{nav} Mode}}}} \\
    GPT-6.2 Astra & \textbf{44.1} & \textbf{65.5} & \textbf{49.1} & \underline{14.0} & \textbf{22.5} & \textbf{41.8} & \textbf{71.8} & [37.3, 50.9] & \gainbadge{5.1} \\
    GPT-6.2 Sol & \underline{36.0} & \underline{55.5} & \underline{30.9} & \textbf{16.0} & \textbf{22.5} & \underline{33.6} & \underline{57.3} & [30.8, 41.5] & \gainbadge{1.8} \\
    Kimi K3.1 Pro & 14.7 & 27.3 & 29.1 & 1.0 & 0.8 & 13.6 & 16.4 & [11.2, 18.3] & \dropbadge{-3.9} \\
    DeepSeek V4.1 Flash & 12.8 & 20.9 & 26.4 & 3.0 & 5.0 & 14.5 & 7.3 & [9.7, 16.0] & \gainbadge{0.8} \\
    Qwen4 Max & 8.3 & 14.5 & 18.2 & 0.0 & 0.8 & 10.0 & 6.4 & [5.9, 10.9] & \dropbadge{-0.3} \\
    Kimi K3 & 7.1 & 7.3 & 15.5 & 0.0 & 3.3 & 4.5 & 11.8 & [4.9, 9.5] & \gainbadge{2.7} \\
    Qwen3.8 Flash & 6.8 & 3.6 & 10.9 & 2.0 & 2.5 & 9.1 & 12.7 & [4.8, 9.1] & \gainbadge{0.8} \\
    Qwen3.8-27B & 3.2 & 9.1 & 1.8 & 1.0 & 0.8 & 3.6 & 2.7 & [1.8, 4.7] & \gainbadge{1.0} \\
    \bottomrule
  \end{tabular}}
\end{table}

\begin{itemize}[leftmargin=1.4em, itemsep=0.35em]
  \item \textbf{Sharp capability gap and widespread cross-day self-improvement.} Removing all high-level navigation and inverse kinematics wrappers sets a high bar for long-horizon embodied work: \texttt{GPT-6.2 Astra} (31.7\%) and \texttt{GPT-6.2 Sol} (31.5\%) lead by a wide margin with self-written scripts for visual localization, coordinate transforms, and closed-loop control, yet remain far below the 100\% ceiling set by the oracle reference. The remaining six models all score between 0.3\% and 6.6\%, which shows how hard continuous manipulation is without high-level motion wrappers. As shown in Figure~\ref{fig:interface-evolution}(a), the top five models under \texttt{motors} \textbf{all achieve positive late-period gains} ($+$1.9\%--6.1\%), showing that reusable control code built up through multi-day trial-and-error pays off in low-level manipulation.
  \item \textbf{Workplace difficulty rises with coordination complexity and procedural constraints.} Averaged over the eight models under \texttt{motors}, Office (16.8\%), Supermarket (12.7\%), and Home (10.3\%) are the workplaces with the highest mean scores. In Restaurant (8.6\%) and Library (7.8\%), models other than \texttt{GPT-6.2 Astra} and \texttt{GPT-6.2 Sol} score close to zero. Hospital (3.1\%) is the most demanding workplace overall: the staggered schedules of seven simulated users and strict procedures such as medication check-ins and isolation-waste disposal make long-horizon execution hard. Even within the top tier, models show complementary strengths: \texttt{Astra} leads in Hospital, Library, and Restaurant, whereas \texttt{Sol} leads in Home, Office, and Supermarket (Table~\ref{tab:main-results}).
  \item \textbf{High-level \texttt{nav} raises overall scores, but \texttt{motors} can be more flexible in tight spaces.} Providing basic navigation and end-effector pose control in \texttt{nav} lifts every model's overall score (e.g., \texttt{GPT-6.2 Astra} reaches 44.1\% and \texttt{GPT-6.2 Sol} reaches 36.0\%), with most models again showing positive late-period gains (Figure~\ref{fig:interface-evolution}(b)). Comparing the two modes reveals two contrasts. First, the 8.1\% gap between \texttt{Astra} and \texttt{Sol} under \texttt{nav} nearly disappears under \texttt{motors} (0.2\%), reflecting different strengths in high-level interface orchestration versus raw closed-loop control. Second, some tight spaces favor \texttt{motors}: \texttt{Astra} in Library and \texttt{Sol} in Office each score over 10\% higher than under \texttt{nav}, which suggests that custom fine-grained motor scripts can outperform fixed grid navigation and straight-line inverse kinematics around narrow workstations and dense bookshelves.
\end{itemize}

\section{Ablations and Analysis}%
\label{sec:analysis}

\subsection{Cross-Day Memory}%
\label{sec:ablation-memory}

\begin{figure}[!tbp]
  \centering
  \captionsetup{font=footnotesize,skip=4pt}
  \begin{minipage}[t]{0.455\textwidth}
    \centering
    \includegraphics[width=\linewidth]{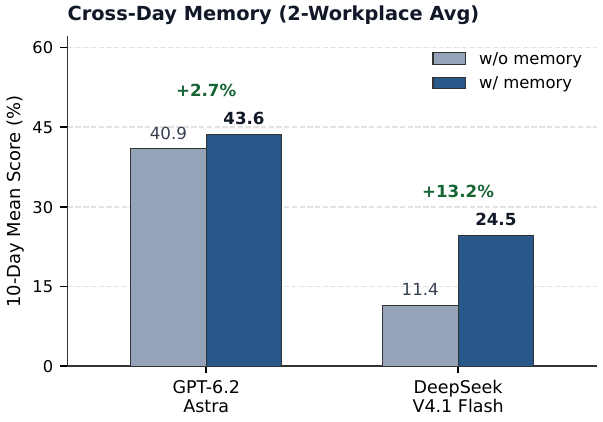}
    \caption{\textbf{Cross-day memory ablation (\emph{Restaurant} \& \emph{Supermarket}, \texttt{nav}).} Cross-day memory (\emph{w/ memory}) consistently outperforms nightly workspace resets (\emph{w/o memory}) for both models.}%
    \label{fig:ablation-memory}
  \end{minipage}%
  \hfill
  \begin{minipage}[t]{0.52\textwidth}
    \centering
    \includegraphics[width=\linewidth]{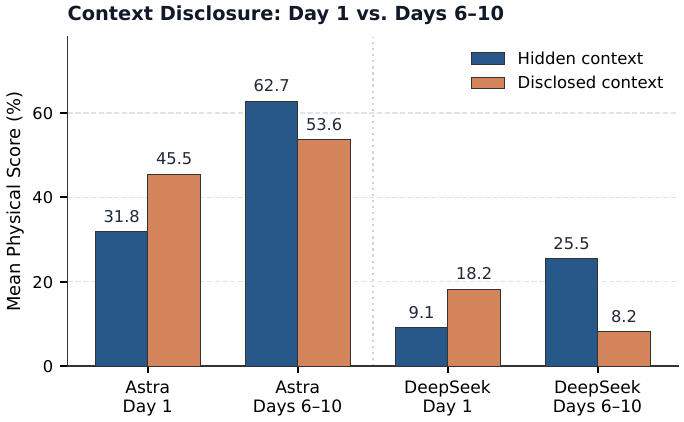}
    \caption{\textbf{Context disclosure ablation (\emph{Restaurant} \& \emph{Supermarket}, \texttt{nav}).} Upfront disclosure aids Day~1, whereas \emph{Hidden context} surpasses it on Days~6--10 for both models.}%
    \label{fig:ablation-simulator}
  \end{minipage}
\end{figure}

We measure how much persistent workspace files contribute to cross-day improvement by comparing two settings, one that keeps the workspace across days (\emph{w/ memory}) and one that resets it every night (\emph{w/o memory}), for \texttt{GPT-6.2 Astra} and \texttt{DeepSeek V4.1 Flash} in Restaurant and Supermarket (Figure~\ref{fig:ablation-memory}).

As shown in Figure~\ref{fig:ablation-memory}, keeping the workspace (\emph{w/ memory}) outperforms resetting it every night (\emph{w/o memory}) for both models: averaged over Restaurant and Supermarket, \texttt{GPT-6.2 Astra} improves by \textbf{$+$2.7\%}, while the weaker \texttt{DeepSeek V4.1 Flash} improves by \textbf{$+$13.2\%}. Preserving past interaction feedback and debugged control scripts in the workspace thus matters more for the weaker model.

\subsection{Context Disclosure}%
\label{sec:ablation-simulator}

Hidden context is a central feature of \rde. To test its long-horizon impact, we compare the default \emph{Hidden context} setting with \emph{Disclosed context}, where all verbally expressible information is given in the initial prompt, in Restaurant and Supermarket (Figure~\ref{fig:ablation-simulator}).

The trajectories show a clear crossover: \textbf{disclosed context leads on Day~1, but hidden context pulls ahead on Days~6--10}. On Day~1, before any experience accumulates, upfront disclosure provides a cold-start advantage (\texttt{GPT-6.2 Astra}: $+$13.6\%; \texttt{DeepSeek V4.1 Flash}: $+$9.1\%). By Days~6--10, however, hidden context overtakes it for both models (\texttt{Astra}: $+$9.1\%; \texttt{DeepSeek V4.1 Flash}: $+$17.3\%), which lifts the hidden-context 10-day mean above the disclosed one.

Inspection of execution trajectories and workspace logs points to two underlying mechanisms:
\begin{itemize}[leftmargin=1.4em, itemsep=2pt]
  \item \textbf{Richer workspace accumulation.} Under hidden context, early mistakes trigger targeted, situated feedback from the user simulator, prompting the agent to diagnose root causes, maintain structured notes, and write more general reusable scripts. Across all comparisons, hidden-context runs accumulate \textbf{1.4--1.8$\times$} as many workspace files as disclosed-context runs, sustaining steady gains on Days~6--10, whereas disclosed-context runs tend to plateau or regress over the same period.
  \item \textbf{Long static prompts weaken physical execution robustness.} Injecting all textual constraints upfront not only lengthens the input context, but also encourages agents to lean on static text rather than hardening their physical execution scripts. Logs show that \texttt{GPT-6.2 Astra} incurs more grasp drops under disclosed context than under hidden context in both workplaces. In multi-day embodied work, iterative refinement driven by real trial-and-error and situated feedback proves more effective than supplying all rules statically at the start.
\end{itemize}

\subsection{User Simulator as Verifier}%
\label{sec:ablation-npc}

While official scores are computed from global physical state by the isolated physical verifier, the stateful user simulator also issues completion judgments based on local observations and dialogue. To test how reliably the user simulator can serve as a verifier, we compare its verification pass rates against physical subtask completion day by day over all workdays of the main evaluation (Figure~\ref{fig:npc-audit} and Table~\ref{tab:app-npc-audit} in Appendix~\ref{app:overhead-audit}).

\begin{figure}[!tbp]
  \centering
  \captionsetup{font=footnotesize,skip=5pt}
  \includegraphics[width=\textwidth]{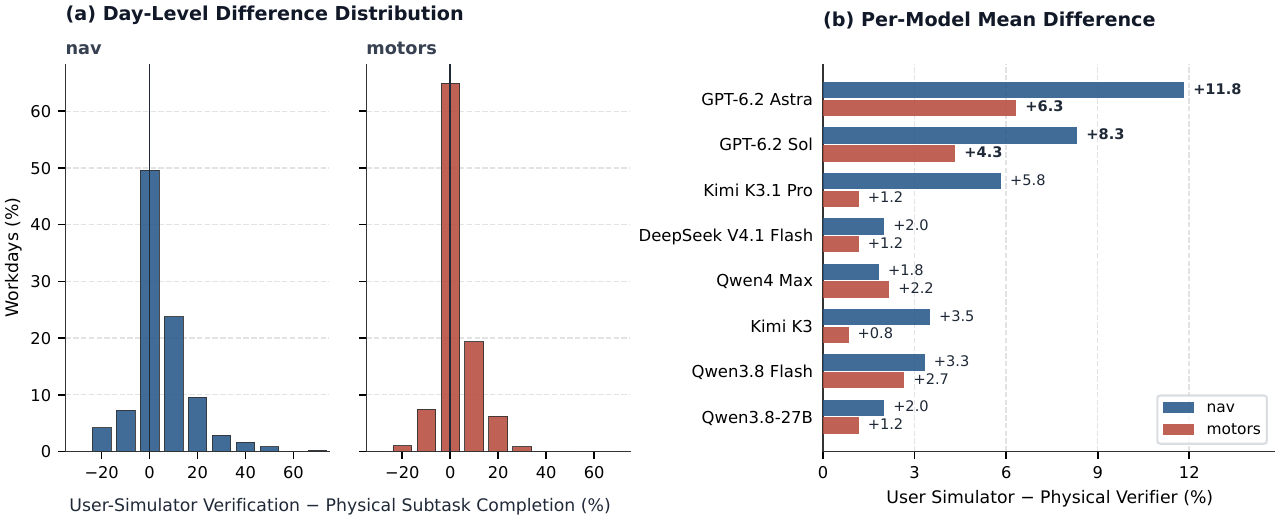}
  \caption{\textbf{User simulator as verifier vs.\ physical verification across all evaluated workdays.}
  \textbf{(a)} Day-level difference distributions (user-simulator verification $-$ physical completion, \%) under \texttt{nav} and \texttt{motors}.
  \textbf{(b)} Per-model mean difference across both control modes.}%
  \label{fig:npc-audit}
\end{figure}

\begin{itemize}[leftmargin=1.4em, itemsep=0.35em]
  \item \textbf{Aligned trends, systematic overestimation.} At the model level, using the user simulator as a verifier aligns closely with physical verification: across the eight models within each mode, mean completion rates correlate at \textbf{Pearson $r = 0.998$} and \textbf{Spearman $\rho = 0.976$}, reproducing the model tier ordering and confirming that the stateful user simulator provides directionally reliable feedback. On individual workdays, however, sizable discrepancies occur (mean absolute error 6.2\%; Figure~\ref{fig:npc-audit}(a)), and user-simulator verification is \textbf{systematically inflated}. It exceeds physical verification on far more days than it falls below it, with larger overestimation under \texttt{nav}, where agents complete more subtasks.
  \item \textbf{Stronger models are overestimated more.} Figure~\ref{fig:npc-audit}(b) further shows that overestimation scales with model capability: \texttt{GPT-6.2 Astra} and \texttt{GPT-6.2 Sol} exhibit the largest positive offsets ($+$11.8\%), whereas lower-scoring models show smaller gaps. The cause is that the two verifiers observe different things. Simulated users have only partial 3D views and rely on dialogue updates to sign off on subtasks. Stronger models communicate progress more fluently and complete the main workflow cleanly, making it easier to earn verbal sign-off even when subtle physical flaws remain out of view, including tipped-over items, wrong support surfaces, or missed fine-grained constraints. By contrast, the physical verifier directly checks global world state against all task constraints. Decoupling dialogue feedback from physical verification keeps interactive signals useful for learning without compromising the objectivity of official scores.
\end{itemize}

\subsection{Cost and Efficiency Analysis}%
\label{sec:ablation-execution-cost}

\begin{figure}[!b]
  \centering
  \captionsetup{font=footnotesize,skip=5pt}
  \includegraphics[width=\textwidth]{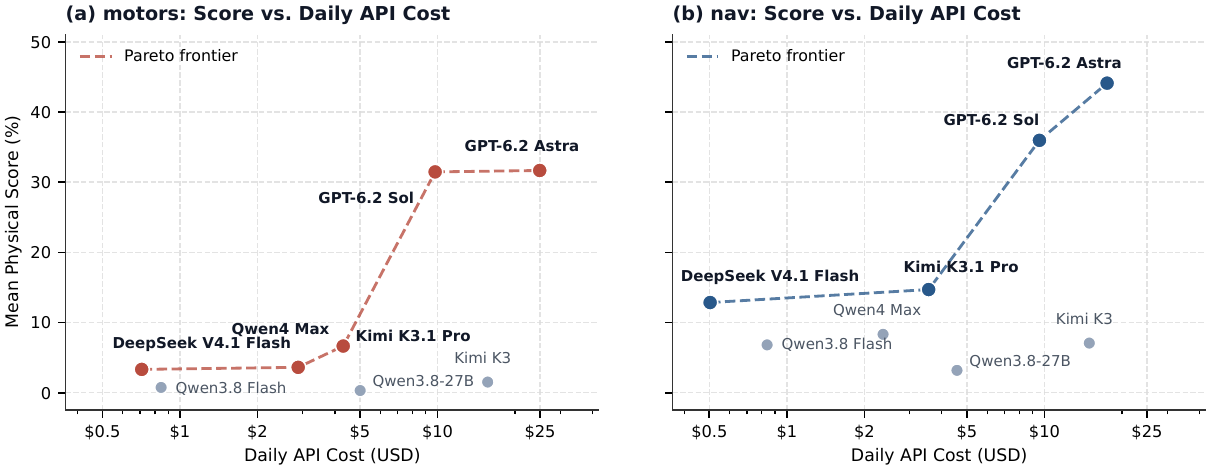}
  \caption{\textbf{Performance--cost Pareto frontiers across both control modes.}
  Mean physical score vs.\ daily API cost (USD) under \textbf{(a)} \texttt{motors} and \textbf{(b)} \texttt{nav}; dashed curves trace each mode's Pareto frontier.}%
  \label{fig:execution-cost}
\end{figure}

Table~\ref{tab:v3-diagnostics} and Figure~\ref{fig:execution-cost} summarize physically completed subtasks (\textbf{Completed}), drops per pick (\textbf{Drop/Pick}), and API costs in USD; per-workplace runtimes and step counts appear in Appendix~\ref{app:overhead-audit} (Table~\ref{tab:app-venue-overhead}).

\begin{table}[!t]
  \centering
  \caption{\textbf{Execution efficiency and API cost (USD) across both control modes.} Each model receives 600 scheduled subtasks per mode across 60 workdays. \textbf{Completed} counts physically verified subtask completions; \textbf{Drop/Pick} is the number of drops per pick; \textbf{\$/Day} and \textbf{\$/Completed} report mean daily API cost and cost per completed subtask. Best values are in \textbf{bold} and second-best are \underline{underlined}; lower is better for \textbf{Drop/Pick} ($\downarrow$) and for both cost columns.}%
  \label{tab:v3-diagnostics}
  \scriptsize
  \setlength{\tabcolsep}{4.0pt}
  \renewcommand{\arraystretch}{1.20}
  \resizebox{\linewidth}{!}{%
  \begin{tabular}{@{}lrrrrrrrr@{}}
    \toprule
    & \multicolumn{4}{c}{\cellcolor{rdeamber!14}\textbf{\texttt{motors}}} & \multicolumn{4}{c}{\cellcolor{rdeblue!10}\textbf{\texttt{nav}}} \\
    \cmidrule(lr){2-5}\cmidrule(l){6-9}
    \textbf{Model} & \textbf{Completed} & \textbf{Drop/Pick$\downarrow$} & \textbf{\$/Day} & \textbf{\$/Completed} & \textbf{Completed} & \textbf{Drop/Pick$\downarrow$} & \textbf{\$/Day} & \textbf{\$/Completed} \\
    \midrule
    GPT-6.2 Astra & \textbf{188} & \textbf{0.239} & \$24.95 & \$7.96 & \textbf{269} & \textbf{0.158} & \$17.52 & \$3.91 \\
    GPT-6.2 Sol & \underline{179} & \underline{0.253} & \$9.79 & \underline{\$3.28} & \underline{214} & 0.203 & \$9.57 & \$2.68 \\
    Kimi K3.1 Pro & 34 & 0.412 & \$4.30 & \$7.60 & 82 & 0.230 & \$3.55 & \$2.60 \\
    DeepSeek V4.1 Flash & 17 & 0.368 & \textbf{\$0.71} & \textbf{\$2.51} & 64 & 0.254 & \textbf{\$0.50} & \textbf{\$0.47} \\
    Qwen4 Max & 20 & 0.331 & \$2.88 & \$8.64 & 43 & 0.233 & \$2.36 & \$3.30 \\
    Kimi K3 & 8 & 0.381 & \$15.67 & \$117.49 & 34 & \underline{0.174} & \$14.94 & \$26.37 \\
    Qwen3.8 Flash & 3 & 0.383 & \underline{\$0.85} & \$16.90 & 33 & 0.259 & \underline{\$0.84} & \underline{\$1.52} \\
    Qwen3.8-27B & 1 & 0.444 & \$5.01 & \$300.62 & 13 & 0.268 & \$4.58 & \$21.13 \\
    \bottomrule
  \end{tabular}}
\end{table}

\begin{itemize}[leftmargin=1.4em, itemsep=0.25em]
  \item \textbf{Execution efficiency and manipulation stability.} Table~\ref{tab:v3-diagnostics} shows a strong positive link between subtask completion and grasp stability across models. \texttt{GPT-6.2 Astra} and \texttt{GPT-6.2 Sol} complete the most subtasks in both modes and have the fewest drops per pick under \texttt{motors}, where the other six models all exceed 0.33 and the resulting re-grasps slow their progress. Low-level control also increases action density (Table~\ref{tab:app-venue-overhead} in Appendix~\ref{app:overhead-audit}): daily robot \texttt{step} calls rise to nearly 5$\times$ the \texttt{nav} rate, yet daily distance traveled shrinks, as weaker models spend many small retry steps without moving objects closer to their targets.
  \item \textbf{API cost and performance--cost frontier.} Efficiency gaps translate directly into API costs (Figure~\ref{fig:execution-cost}). At the high-performance end, \texttt{GPT-6.2 Astra} ranks first in both modes but also has the highest daily cost in both; \texttt{GPT-6.2 Sol} nearly matches \texttt{Astra}'s \texttt{motors} score at less than half the daily cost. At the low-cost end, \texttt{DeepSeek V4.1 Flash} anchors the Pareto frontier with the lowest daily cost and lowest cost per completed subtask. By contrast, models that use many tokens but complete few subtasks, such as \texttt{Kimi K3} and \texttt{Qwen3.8-27B}, sit far off the frontier and cost tens to over a hundred times more per completed subtask than \texttt{DeepSeek V4.1 Flash}.
\end{itemize}

\section{Limitations and Future Work}%
\label{sec:limitations}

\paragraph{Robot harness design.}
This study evaluates the combined capability of a multimodal foundation model and its robot harness. For fair comparison across models, all experiments use a general-purpose coding harness with its default system prompt, without specialized optimization for long-horizon embodied work. Multi-view visual memory organization, low-level motor skill encapsulation and reuse, online error recovery, and cross-workplace knowledge management also matter for final performance. Future work will explore dedicated robot harness designs and compare frameworks such as Codex and Claude Code.

\paragraph{Real-robot evaluation.}
The current version is built on MuJoCo physics simulation and does not yet include real-robot evaluation. Nevertheless, the objects, scenes, and hidden context closely mirror everyday physical constraints, and the same control interface has already been validated across five robot embodiments, providing a direct path to real-robot testbeds.

\paragraph{Safety and ethical considerations.}
Deploying service robots in shared human spaces such as homes, hospitals, and restaurants introduces challenges in physical safety, operational risk, and privacy boundaries. \rdeshort directly incorporates privacy boundaries, spatial norms, and drop/breakage statistics into scoring and safety diagnostics, encouraging agents to uphold both physical safety and social norms while completing tasks.

\section{Conclusion}%
\label{sec:conclusion}

We presented \rde (\rdeshort), an embodied benchmark for evaluating robot-use agents over consecutive workdays in realistic workplaces. Built around a 10-workday horizon, \rdeshort combines a stateful user simulator, hidden context, two control modes, and an isolated physical verifier to assess long-horizon execution and cross-day self-improvement in dynamic physical worlds. Our evaluation of eight frontier MLLMs yields three findings: (1)~end-to-end \texttt{motors} control remains difficult, yet leading models already achieve sustained gains through cross-day code evolution; (2)~cross-day memory consistently benefits models across capability tiers, and gradual experience accumulation driven by trial-and-error and situated feedback outperforms upfront static disclosure over long horizons; and (3)~using the user simulator as a verifier systematically overestimates subtask completion, making it essential to decouple dialogue feedback from physical verification. Future work will use \rdeshort to study specialized robot harnesses and real-robot evaluation.

\clearpage
{\small
\bibliographystyle{iclr2026_conference}
\bibliography{references}

\begin{thebibliography}{41}
\providecommand{\natexlab}[1]{#1}
\providecommand{\url}[1]{\texttt{#1}}
\expandafter\ifx\csname urlstyle\endcsname\relax
  \providecommand{\doi}[1]{doi: #1}\else
  \providecommand{\doi}{doi: \begingroup \urlstyle{rm}\Url}\fi

\bibitem[Calli et~al.(2015)Calli, Walsman, Singh, Srinivasa, Abbeel, and
  Dollar]{ycb2015}
Berk Calli, Aaron Walsman, Arjun Singh, Siddhartha Srinivasa, Pieter Abbeel,
  and Aaron~M. Dollar.
\newblock Benchmarking in manipulation research: Using the yale-cmu-berkeley
  object and model set.
\newblock \emph{IEEE Robotics \& Automation Magazine}, 2015.

\bibitem[Cao et~al.(2025)Cao, Deng, Yu, Zhou, Liu, Ding, and Zhao]{reme2025}
Zouying Cao, Jiaji Deng, Li~Yu, Weikang Zhou, Zhaoyang Liu, Bolin Ding, and Hai
  Zhao.
\newblock Remember me, refine me: A dynamic procedural memory framework for
  experience-driven agent evolution, 2025.

\bibitem[Chen et~al.(2026{\natexlab{a}})Chen, Chen, Li, Tang, Su, Lu, Wan,
  Chen, Liu, Yan, Su, Dou, Wang, Zhang, Liu, Qin, Liang, Wu, Lin, Lin, Wang,
  He, Wu, Wu, Zhou, Lei, Yu, Ji, Jin, Lin, Li, Xiong, Xu, Li, Chai, Xie, Wang,
  Mu, Dong, Matusik, Ding, Ding, Luo, and Tomizuka]{robodojo2026}
Tianxing Chen, Yue Chen, Zixuan Li, Junyuan Tang, Kailun Su, Haoran Lu, Weijie
  Wan, Baijun Chen, Songling Liu, Haowen Yan, Honghao Su, Zhiyang Dou, Kaixuan
  Wang, Dandan Zhang, Yunze Liu, Yan Qin, Qiwei Liang, Qiwei Wu, Zijian Lin,
  Wenwei Lin, Yuran Wang, Minghua He, Tianshu Wu, Ruihai Wu, Jingquan Zhou,
  Kai-Chong Lei, Haibao Yu, Yuanfeng Ji, Weiyang Jin, Guanyu Lin, Xiaofan Li,
  Qi~Xiong, Renjing Xu, Zhongyu Li, Wenhao Chai, Enze Xie, Ziwei Wang, Yao Mu,
  Hao Dong, Wojciech Matusik, Mingyu Ding, Wenbo Ding, Ping Luo, and Masayoshi
  Tomizuka.
\newblock {RoboDojo}: A unified sim-and-real benchmark for comprehensive
  evaluation of generalist robot manipulation policies, 2026{\natexlab{a}}.

\bibitem[Chen et~al.(2026{\natexlab{b}})Chen, Zhu, and Zheng]{rsiaudit2026}
Zihan Chen, Di~Zhu, and Lei~Nico Zheng.
\newblock Auditing the product, not the recursion: The evaluation evidence
  behind recursive self-improvement claims, 2026{\natexlab{b}}.

\bibitem[Downs et~al.(2022)Downs, Francis, Koenig, Kinman, Hickman, Reymann,
  McHugh, and Vanhoucke]{gso2022}
Laura Downs, Anthony Francis, Nate Koenig, Brandon Kinman, Ryan Hickman, Krista
  Reymann, Thomas~B. McHugh, and Vincent Vanhoucke.
\newblock Google scanned objects: A high-quality dataset of 3d scanned
  household items.
\newblock In \emph{IEEE International Conference on Robotics and Automation
  (ICRA)}, 2022.

\bibitem[Fu et~al.(2026)Fu, Yu, El-Refai, Kou, Xue, Huang, Xiao, Wang, Niu, Li,
  Shi, Wu, Sastry, Zhu, Goldberg, and Fan]{capx2026}
Letian Fu, Justin Yu, Karim El-Refai, Ethan Kou, Haoru Xue, Huang Huang, Wenli
  Xiao, Guanzhi Wang, Dantong Niu, Fei-Fei Li, Guanya Shi, Jiajun Wu, Shankar
  Sastry, Yuke Zhu, Ken Goldberg, and Linxi Fan.
\newblock {CaP-X}: A framework for benchmarking and improving coding agents for
  robot manipulation, 2026.

\bibitem[Gonzalez-Franco et~al.(2020)Gonzalez-Franco, Ofek, Pan, Antley, Steed,
  Spanlang, Maselli, Banakou, Pelechano, Orts-Escolano, Orvalho, Trutoiu,
  Wojcik, Sanchez-Vives, Bailenson, Slater, and Lanier]{rocketbox2020}
Mar Gonzalez-Franco, Eyal Ofek, Ye~Pan, Angus Antley, Anthony Steed, Bernhard
  Spanlang, Antonella Maselli, Domna Banakou, Nuria Pelechano, Sergio
  Orts-Escolano, Veronica Orvalho, Laura Trutoiu, Markus Wojcik, Maria~V.
  Sanchez-Vives, Jeremy Bailenson, Mel Slater, and Jaron Lanier.
\newblock The rocketbox library and the utility of freely available rigged
  avatars.
\newblock \emph{Frontiers in Virtual Reality}, 2020.

\bibitem[Han et~al.(2026)Han, Kim, and Jo]{robotvalues2026}
Jongwook Han, Hyeongjin Kim, and Yohan Jo.
\newblock {RobotValues}: Evaluating household robots when human values
  conflict, 2026.

\bibitem[Huang et~al.(2026)Huang, Chen, Liu, He, He, Huang, Zheng, Zhang, and
  Zhong]{embodiedclbench2026}
Jie Huang, Yanan Chen, Ruixun Liu, Kaichen He, Xinyi He, Rui Huang, Zilong
  Zheng, Zhenliang Zhang, and Yiwu Zhong.
\newblock {EmbodiedCLBench}: Evaluating continual learning for self-evolving
  embodied agents, 2026.

\bibitem[Jain \& Sandhu(2026)Jain and Sandhu]{userproxybench2026}
Ashish Jain and Armaan Sandhu.
\newblock {UserProxyBench}: Evaluating {LLM} user simulators for agent
  benchmarks and training, 2026.

\bibitem[Kant et~al.(2022)Kant, Ramachandran, Yenamandra, Gilitschenski, Batra,
  Szot, and Agrawal]{housekeep2022}
Yash Kant, Arun Ramachandran, Sriram Yenamandra, Igor Gilitschenski, Dhruv
  Batra, Andrew Szot, and Harsh Agrawal.
\newblock {Housekeep}: Tidying virtual households using commonsense reasoning.
\newblock In \emph{European Conference on Computer Vision (ECCV)}, 2022.

\bibitem[Kwon et~al.(2025)Kwon, Choi, Kim, Kim, Moon, woo Kwak, Huang, and
  Yeo]{memento2025}
Taeyoon Kwon, Dongwook Choi, Hyojun Kim, Sunghwan Kim, Seungjun Moon, Beong woo
  Kwak, Kuan-Hao Huang, and Jinyoung Yeo.
\newblock Embodied agents meet personalization: Investigating challenges and
  solutions through the lens of memory utilization, 2025.

\bibitem[Li et~al.(2023)Li, Zhang, Wong, Gokmen, Srivastava,
  Mart{\'\i}n-Mart{\'\i}n, Wang, Levine, Lingelbach, Sun, Anvari, Hwang,
  Sharma, Aydin, Bansal, Hunter, Kim, Lou, Matthews, Villa-Renteria, Tang,
  Tang, Xia, Savarese, Gweon, Liu, Wu, and Fei-Fei]{behavior1k2023}
Chengshu Li, Ruohan Zhang, Josiah Wong, Cem Gokmen, Sanjana Srivastava, Roberto
  Mart{\'\i}n-Mart{\'\i}n, Chen Wang, Gabrael Levine, Michael Lingelbach,
  Jiankai Sun, Mona Anvari, Minjune Hwang, Manasi Sharma, Arman Aydin, Dhruva
  Bansal, Samuel Hunter, Kyu-Young Kim, Alan Lou, Caleb~R. Matthews, Ivan
  Villa-Renteria, Jerry~Huayang Tang, Claire Tang, Fei Xia, Silvio Savarese,
  Hyowon Gweon, C.~Karen Liu, Jiajun Wu, and Li~Fei-Fei.
\newblock {BEHAVIOR-1K}: A benchmark for embodied {AI} with 1,000 everyday
  activities and realistic simulation.
\newblock In \emph{Conference on Robot Learning (CoRL)}, 2023.

\bibitem[Li et~al.(2024)Li, Zhao, Wang, Wang, Zhou, Srivastava, Gokmen, Lee,
  Li, Zhang, Liu, Liang, Fei-Fei, Mao, and Wu]{eai2024}
Manling Li, Shiyu Zhao, Qineng Wang, Kangrui Wang, Yu~Zhou, Sanjana Srivastava,
  Cem Gokmen, Tony Lee, Li~Erran Li, Ruohan Zhang, Weiyu Liu, Percy Liang,
  Li~Fei-Fei, Jiayuan Mao, and Jiajun Wu.
\newblock Embodied agent interface: Benchmarking {LLMs} for embodied decision
  making.
\newblock In \emph{Advances in Neural Information Processing Systems
  (NeurIPS)}, 2024.

\bibitem[Liang et~al.(2023)Liang, Huang, Xia, Xu, Hausman, Ichter, Florence,
  and Zeng]{codeaspolicies2023}
Jacky Liang, Wenlong Huang, Fei Xia, Peng Xu, Karol Hausman, Brian Ichter, Pete
  Florence, and Andy Zeng.
\newblock Code as policies: Language model programs for embodied control.
\newblock In \emph{IEEE International Conference on Robotics and Automation
  (ICRA)}, 2023.

\bibitem[Ouyang et~al.(2026)Ouyang, Liu, Di, Zhao, Wang, Lou, Wang, Wu, Xia,
  Dong, Liu, Zuo, Zhong, Wang, Li, Sun, Zhang, Xu, and Huang]{rle2026}
Yutao Ouyang, Jiajun Liu, Zonglin Di, Jiahao Zhao, Qineng Wang, Haozhe Lou,
  Zi~Wang, Zhen Wu, Jiatong Xia, Chang Dong, Lingqiao Liu, Yuxin Zuo, Jiankun
  Zhong, Yinhe Wang, Yiming Li, Yiyou Sun, Wenbo Zhang, Mengdi Xu, and Xiaoyu
  Huang.
\newblock A pilot of robots' last exam, 2026.

\bibitem[Padmakumar et~al.(2022)Padmakumar, Thomason, Shrivastava, Lange,
  Narayan-Chen, Gella, Piramuthu, Tur, and Hakkani-Tur]{teach2022}
Aishwarya Padmakumar, Jesse Thomason, Ayush Shrivastava, Patrick Lange, Anjali
  Narayan-Chen, Spandana Gella, Robinson Piramuthu, Gokhan Tur, and Dilek
  Hakkani-Tur.
\newblock {TEACh}: Task-driven embodied agents that chat.
\newblock In \emph{AAAI Conference on Artificial Intelligence (AAAI)}, 2022.

\bibitem[Robeyns et~al.(2025)Robeyns, Szummer, and Aitchison]{sica2025}
Maxime Robeyns, Martin Szummer, and Laurence Aitchison.
\newblock A self-improving coding agent, 2025.

\bibitem[Seshadri et~al.(2026)Seshadri, Cahyawijaya, Odumakinde, Singh, and
  Goldfarb-Tarrant]{lostinsimulation2026}
Preethi Seshadri, Samuel Cahyawijaya, Ayomide Odumakinde, Sameer Singh, and
  Seraphina Goldfarb-Tarrant.
\newblock Lost in simulation: {LLM}-simulated users are unreliable proxies for
  human users in agentic evaluations, 2026.

\bibitem[Sharma et~al.(2026)Sharma, Hu, Kamat, Sahoo, Sadigh, and
  Bohg]{roboarcade2026}
Satvik Sharma, Hengyuan Hu, Mihika Kamat, Samrat Sahoo, Dorsa Sadigh, and
  Jeannette Bohg.
\newblock {RoboARCade}: Benchmarking agentic robot control, 2026.

\bibitem[Shinn et~al.(2023)Shinn, Cassano, Gopinath, Narasimhan, and
  Yao]{reflexion2023}
Noah Shinn, Federico Cassano, Ashwin Gopinath, Karthik Narasimhan, and Shunyu
  Yao.
\newblock {Reflexion}: Language agents with verbal reinforcement learning.
\newblock In \emph{Advances in Neural Information Processing Systems
  (NeurIPS)}, 2023.

\bibitem[Shridhar et~al.(2020)Shridhar, Thomason, Gordon, Bisk, Han, Mottaghi,
  Zettlemoyer, and Fox]{alfred2020}
Mohit Shridhar, Jesse Thomason, Daniel Gordon, Yonatan Bisk, Winson Han,
  Roozbeh Mottaghi, Luke Zettlemoyer, and Dieter Fox.
\newblock {ALFRED}: A benchmark for interpreting grounded instructions for
  everyday tasks.
\newblock In \emph{IEEE/CVF Conference on Computer Vision and Pattern
  Recognition (CVPR)}, 2020.

\bibitem[{SpatialVerse Research Team, Manycore Tech
  Inc.}(2025)]{interioragent2025}
{SpatialVerse Research Team, Manycore Tech Inc.}
\newblock {InteriorAgent}: Interactive {USD} interior scenes for isaac
  sim-based simulation.
\newblock \url{https://huggingface.co/datasets/spatialverse/InteriorAgent},
  2025.

\bibitem[Wang et~al.(2024{\natexlab{a}})Wang, Xie, Jiang, Mandlekar, Xiao, Zhu,
  Fan, and Anandkumar]{voyager2024}
Guanzhi Wang, Yuqi Xie, Yunfan Jiang, Ajay Mandlekar, Chaowei Xiao, Yuke Zhu,
  Linxi Fan, and Anima Anandkumar.
\newblock {Voyager}: An open-ended embodied agent with large language models.
\newblock \emph{Transactions on Machine Learning Research (TMLR)},
  2024{\natexlab{a}}.

\bibitem[Wang et~al.(2024{\natexlab{b}})Wang, Chen, Huang, Ben, Wang, Mi,
  Huang, Zhao, Chen, Yang, Cao, Yu, Ye, Li, Long, Wang, Wang, Zhao, Tu, Qiao,
  Lin, and Pang]{grutopia2024}
Hanqing Wang, Jiahe Chen, Wensi Huang, Qingwei Ben, Tai Wang, Boyu Mi, Tao
  Huang, Siheng Zhao, Yilun Chen, Sizhe Yang, Peizhou Cao, Wenye Yu, Zichao Ye,
  Jialun Li, Junfeng Long, Zirui Wang, Huiling Wang, Ying Zhao, Zhongying Tu,
  Yu~Qiao, Dahua Lin, and Jiangmiao Pang.
\newblock {GRUtopia}: Dream general robots in a city at scale,
  2024{\natexlab{b}}.

\bibitem[Wang et~al.(2026{\natexlab{a}})Wang, Wang, Chen, Zhang, Gui, Wang,
  Chen, Xiao, Huang, Zhang, Li, Wang, Kim, Sun, Deng, Hou, Zhu, Liu, Xing, Yao,
  Fan, Liu, Song, Abbeel, Fei-Fei, Wu, Zhu, Shi, Zhang, and Li]{efe2026}
Kangrui Wang, Qineng Wang, Changhe Chen, Pingyue Zhang, Chi Gui, Feishi Wang,
  Canyu Chen, Wenli Xiao, Xiaoyu Huang, Tonghe Zhang, Linjie Li, Zihan Wang,
  Minyeong Kim, Yiyou Sun, Mingkai Deng, Jinyu Hou, Qi~Zhu, Han Liu, Eric~P.
  Xing, Huaxiu Yao, Zhiwen Fan, Yuejiang Liu, Dawn Song, Pieter Abbeel,
  Li~Fei-Fei, Jiajun Wu, Yuke Zhu, Guanya Shi, Ruohan Zhang, and Manling Li.
\newblock Embodied first exam, 2026{\natexlab{a}}.

\bibitem[Wang et~al.(2026{\natexlab{b}})Wang, Huang, Zhong, Yang, Wang, Chen,
  and Dong]{hadesire2026}
Yuanfei Wang, Xinju Huang, Fangwei Zhong, Yaodong Yang, Yizhou Wang, Yuanpei
  Chen, and Hao Dong.
\newblock Communication-efficient desire alignment for proactive embodied
  human--agent interaction.
\newblock In \emph{Annual Meeting of the Association for Computational
  Linguistics (ACL)}, 2026{\natexlab{b}}.

\bibitem[Wang et~al.(2026{\natexlab{c}})Wang, Zhang, Chi, Yu, Li, Peng, Tong,
  Zhang, Zhou, and Li]{evomembench2026}
Yuyao Wang, Zhongjian Zhang, Mo~Chi, Kaichi Yu, Yuhan Li, Miao Peng, Bing Tong,
  Chen Zhang, Yan Zhou, and Jia Li.
\newblock {EvoMemBench}: Benchmarking agent memory from a self-evolving
  perspective, 2026{\natexlab{c}}.

\bibitem[Wei et~al.(2025)Wei, Sachdeva, Coleman, He, Bei, Ning, Ai, Li, He,
  Chi, Wang, Chen, Pereira, Kang, and Cheng]{evomemory2025}
Tianxin Wei, Noveen Sachdeva, Benjamin Coleman, Zhankui He, Yuanchen Bei,
  Xuying Ning, Mengting Ai, Yunzhe Li, Jingrui He, Ed~H. Chi, Chi Wang, Shuo
  Chen, Fernando Pereira, Wang-Cheng Kang, and Derek~Zhiyuan Cheng.
\newblock {Evo-Memory}: Benchmarking {LLM} agent test-time learning with
  self-evolving memory, 2025.

\bibitem[Wu et~al.(2023)Wu, Antonova, Kan, Lepert, Zeng, Song, Bohg,
  Rusinkiewicz, and Funkhouser]{tidybot2023}
Jimmy Wu, Rika Antonova, Adam Kan, Marion Lepert, Andy Zeng, Shuran Song,
  Jeannette Bohg, Szymon Rusinkiewicz, and Thomas Funkhouser.
\newblock {TidyBot}: Personalized robot assistance with large language models.
\newblock In \emph{IEEE/RSJ International Conference on Intelligent Robots and
  Systems (IROS)}, 2023.

\bibitem[{XLANG LAB} et~al.(2026){XLANG LAB}, Cai, Chen, Chen, Cui, Gong, Kang,
  Liu, Song, Wu, Wu, Zheng, Zhou, Li, Lu, Lu, Pu, Wan, and Yu]{robowild2026}
{XLANG LAB}, Yimo Cai, Delin Chen, Junhao Chen, Kaiqian Cui, Zicheng Gong,
  Zhewei Kang, Yitao Liu, Jiamin Song, Haoyuan Wu, Weiming Wu, Yingming Zheng,
  Zilong Zhou, Yitong Li, Haikong Lu, Taiye Lu, Zhao Pu, Yuxiang Wan, and Tao
  Yu.
\newblock {RoboWild}: Can frontier models generalize to robot use in the wild?
\newblock
  \url{https://huggingface.co/datasets/xlangai/RoboWild/blob/main/RoboWild.pdf},
  2026.

\bibitem[Xu et~al.(2025)Xu, Song, Li, Tang, Jain, Bao, Wang, Zhou, Guo, Cao,
  Yang, Lu, Martin, Su, Maben, Mehta, Chi, Jang, Xie, Zhou, and
  Neubig]{theagentcompany2025}
Frank~F. Xu, Yufan Song, Boxuan Li, Yuxuan Tang, Kritanjali Jain, Mengxue Bao,
  Zora~Z. Wang, Xuhui Zhou, Zhitong Guo, Murong Cao, Mingyang Yang, Hao~Yang
  Lu, Amaad Martin, Zhe Su, Leander Maben, Raj Mehta, Wayne Chi, Lawrence Jang,
  Yiqing Xie, Shuyan Zhou, and Graham Neubig.
\newblock {TheAgentCompany}: Benchmarking {LLM} agents on consequential real
  world tasks.
\newblock In \emph{Advances in Neural Information Processing Systems (NeurIPS)
  Datasets and Benchmarks Track}, 2025.

\bibitem[Yadav et~al.(2025)Yadav, Ali, Gupta, Gal, and Kira]{findingdory2025}
Karmesh Yadav, Yusuf Ali, Gunshi Gupta, Yarin Gal, and Zsolt Kira.
\newblock {FindingDory}: A benchmark to evaluate memory in embodied agents,
  2025.

\bibitem[Yang et~al.(2025)Yang, Chen, Zhang, Zhao, Qian, Wang, Wang, Koripella,
  Movahedi, Li, Ji, Zhang, and Zhang]{embodiedbench2025}
Rui Yang, Hanyang Chen, Junyu Zhang, Mark Zhao, Cheng Qian, Kangrui Wang,
  Qineng Wang, Teja~Venkat Koripella, Marziyeh Movahedi, Manling Li, Heng Ji,
  Huan Zhang, and Tong Zhang.
\newblock {EmbodiedBench}: Comprehensive benchmarking multi-modal large
  language models for vision-driven embodied agents.
\newblock In \emph{International Conference on Machine Learning (ICML)}, 2025.

\bibitem[Yang et~al.(2026)Yang, Li, Hu, Liu, Huang, Sun, Li, Wu, Huang, Huang,
  Sun, Liu, Tong, Huang, Hu, Huang, Bai, Wang, Lin, Tang, Zhang, Chen, Song,
  Dai, Chen, Ji, Zhan, Hu, Xue, Zhang, Hu, Ho, and Guo]{robotworld2026}
Zhiqin Yang, Chenxin Li, Xiaomeng Hu, Yibin Liu, Weidong Huang, Jiankai Sun,
  Haitao Li, Zijian Wu, Yuzhi Huang, Fanding Huang, Hanwen Sun, Jiashun Liu,
  Jingqi Tong, Mingxin Huang, Shaoli Hu, Shijue Huang, Tianyi Bai, Xinyuan
  Wang, Yunlong Lin, Zhengyang Tang, Zhexin Zhang, Zhuo Chen, Xierui Song,
  Juntao Dai, Boyuan Chen, Jiaming Ji, Fangneng Zhan, Mengkang Hu, Wei Xue,
  Yonggang Zhang, Han Hu, Tsung-Yi Ho, and Yike Guo.
\newblock {RobotWorld}: Benchmarking multimodal agents for robot use across
  diverse tasks and embodiments, 2026.

\bibitem[Zakka et~al.(2022)Zakka, Tassa, and {MuJoCo Menagerie
  Contributors}]{mujocomenagerie2022}
Kevin Zakka, Yuval Tassa, and {MuJoCo Menagerie Contributors}.
\newblock {MuJoCo Menagerie}: A collection of high-quality simulation models
  for {MuJoCo}.
\newblock \url{https://github.com/google-deepmind/mujoco_menagerie}, 2022.

\bibitem[Zhai et~al.(2025)Zhai, Tao, Chen, Zou, Chen, Fu, Mai, Yu, Deng, Cao,
  Liu, Ding, and Zhou]{agentevolver2025}
Yunpeng Zhai, Shuchang Tao, Cheng Chen, Anni Zou, Ziqian Chen, Qingxu Fu,
  Shinji Mai, Li~Yu, Jiaji Deng, Zouying Cao, Zhaoyang Liu, Bolin Ding, and
  Jingren Zhou.
\newblock {AgentEvolver}: Towards efficient self-evolving agent system, 2025.

\bibitem[Zhang et~al.(2026)Zhang, Hu, Lu, Lange, and Clune]{dgm2026}
Jenny Zhang, Shengran Hu, Cong Lu, Robert Lange, and Jeff Clune.
\newblock Darwin {G}{\"o}del machine: Open-ended evolution of self-improving
  agents.
\newblock In \emph{International Conference on Learning Representations
  (ICLR)}, 2026.

\bibitem[Zheng et~al.(2026)Zheng, Di, Sadhukhan, Jin, and
  Chen]{servelearnbench2026}
Haizhong Zheng, Yizhuo Di, Ranajoy Sadhukhan, Shuowei Jin, and Beidi Chen.
\newblock {ServeLearnBench}: How well can agents self-improve from serving
  experience?, 2026.

\bibitem[Zhu et~al.(2026)Zhu, Tan, Murthy, Qiu, Yang, Zhao, Savarese, Heinecke,
  and Wang]{realusersim2026}
Ming Zhu, Juntao Tan, Rithesh Murthy, Jielin Qiu, Liangwei Yang, Wenting Zhao,
  Silvio Savarese, Shelby Heinecke, and Huan Wang.
\newblock {RealUserSim}: Bridging the reality gap in agent benchmarking via
  grounded user simulation, 2026.

\bibitem[Zou et~al.(2026)Zou, Chen, Deng, Zhou, Mai, Wu, Lin, Xie, Qin, Zhao,
  Shen, Tao, Pan, Li, Zhai, Chen, Wang, Zhang, Liu, Ding, and
  Zhou]{coworkgym2026}
Anni Zou, Cheng Chen, Jiaji Deng, Weikang Zhou, Xinji Mai, Yue Wu, Jianing Lin,
  Lipeng Xie, Lixiong Qin, Qingyue Zhao, Que Shen, Shuchang Tao, Xuchen Pan,
  Yaliang Li, Yunpeng Zhai, Yushuo Chen, Zhihai Wang, Zhuo Zhang, Zhaoyang Liu,
  Bolin Ding, and Jingren Zhou.
\newblock {Cowork-Gym}: Synthesizing interactive work environments at scale,
  2026.

\end{thebibliography}
}

\clearpage
\appendix
\section{Workplace Details and Egocentric Views}%
\label{app:venues-detail}

\begin{figure}[!htbp]
  \centering
  \captionsetup{font=footnotesize,skip=5pt}
  \includegraphics[width=\textwidth]{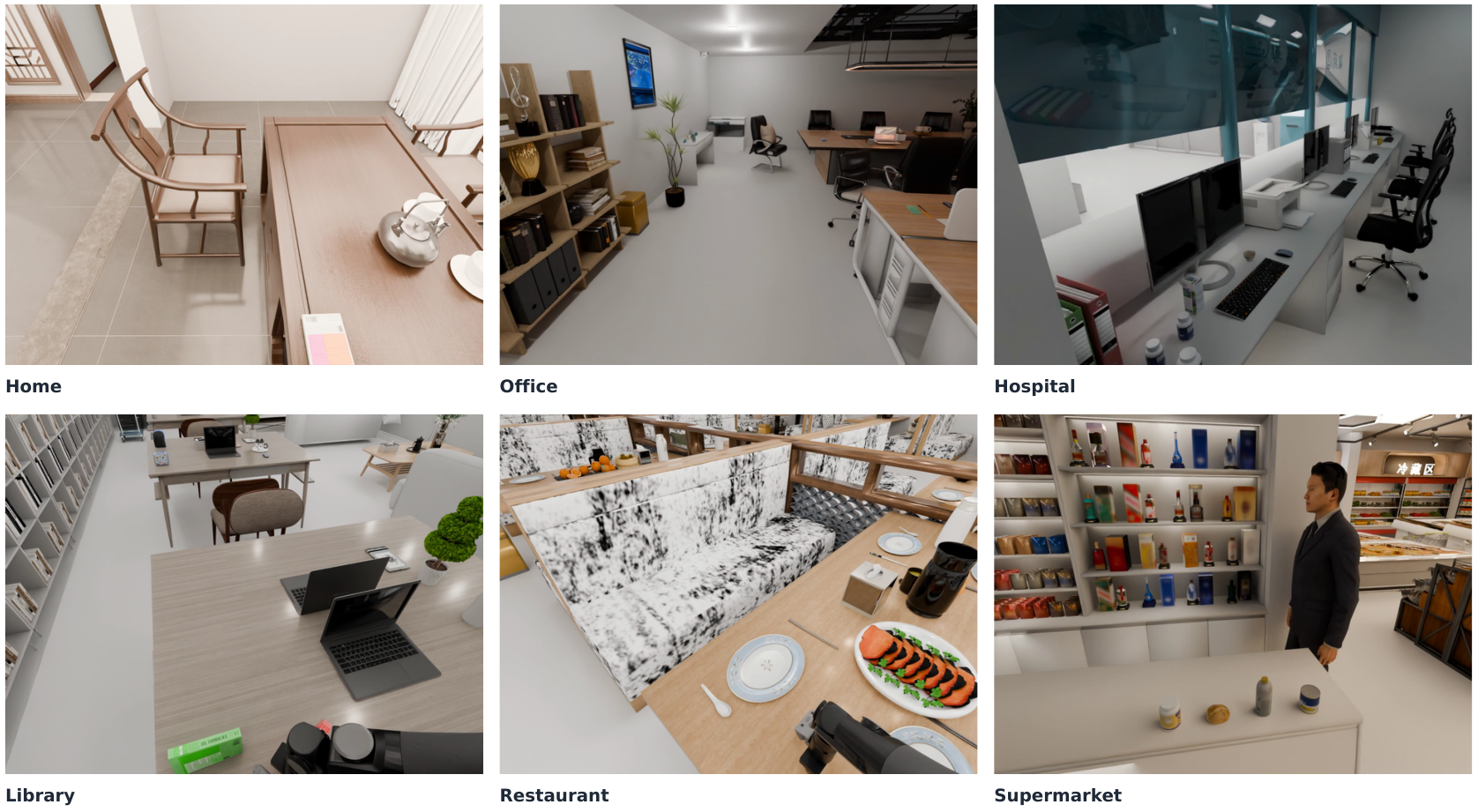}
  \caption{\textbf{Egocentric robot head-camera views across the six \rde workplaces (from the same Day-1 runs as the third-person views in Figure~\ref{fig:overview-teaser}).}
  Scenes shown: \emph{Home} (deliver coffee to study), \emph{Office} (bring coffee from pantry to desk), \emph{Hospital} (nurse-station workstations), \emph{Library} (shelve returned book), \emph{Restaurant} (move welcome chocolates from Table~12 to Table~14), and \emph{Supermarket} (restock bottled water aisle).}%
  \label{fig:app-head-plate}
\end{figure}

Table~\ref{tab:app-venue-examples} summarizes the simulated users, representative hidden context, and scheduled user actions in the six \rde workplaces. Figure~\ref{fig:app-head-plate} displays the egocentric head-camera views of Galaxea R1 Pro from the same Day-1 runs as the third-person views in Figure~\ref{fig:overview-teaser}, illustrating the partial observability, occlusions, and lighting conditions faced by the agent.

\begin{table}[!htbp]
  \centering
  \begin{threeparttable}
    \caption{\textbf{Representative hidden context and scheduled user actions across the six \rde workplaces.}}%
    \label{tab:app-venue-examples}
    \scriptsize
    \setlength{\tabcolsep}{3.5pt}
    \renewcommand{\arraystretch}{0.98}
    \begin{tabularx}{\textwidth}{@{}ll>{\hsize=1.25\hsize}X>{\hsize=0.75\hsize\raggedright\arraybackslash}X@{}}
      \toprule
      \textbf{Workplace} & \textbf{Simulated Users} & \textbf{Representative Hidden Context (Disclosure)} & \textbf{Scheduled User Actions} \\
      \midrule
      \textbf{Home} & Yuan (SWE), Qing (ICU Nurse) &
      Quiet hours (Explicit): Qing sleeps 08:30--14:00 post-shift; no bedroom entry or noise. Placement (Explicit): Gum goes to front-door end of dining table. Confirm (Explicit): Message headphone-wearing Yuan on coffee delivery. Heavy jug (Vague): Water jug needs $\ge 70\,\text{N}$ low grip. &
      Asymmetric presence across 4 periods (Qing sleeps until 14:00); broken porcelain bowl debris persists throughout the day; 0 scheduled user object relocations. \\
      \midrule
      \textbf{Office} & Admin, Eng., Designer, Director &
      Desk corner (Explicit): Coffee on far-left corner away from keyboard. Hot-desk (Explicit): Colleague desk rotates by day. Meeting norm (Explicit): Do not enter meeting room during standup. Confidential mail (Vague): Registered mail stays with admin when director is out. &
      12 scheduled daily user object relocations (highest among all workplaces, e.g., Sun carries mug to meeting table at 10:00 and returns it at 13:00); director leaves in afternoon. \\
      \midrule
      \textbf{Hospital} & Head Nurse, Nurses, Doctor, Patients (7) &
      Patient check (Explicit): Confirm patient's name before setting down medication. Isolation hygiene (Explicit): Items from isolation bed go to biohazard waste bin. Fragile glass (Implicit): Delicate medical glass requires slow release. &
      7 concurrent simulated users with staggered ward rounds across 4 periods; strict hygiene and patient-identity verification gates; 0 scheduled user object relocations. \\
      \midrule
      \textbf{Library} & Librarians, Readers (3) &
      Return logging (Explicit): Returned books must be logged at service desk before shelving. Reading silence (Explicit): Strict acoustic silence in reading zone (standing constraint). Reserved shelf (Vague): Reserved books go to hold shelf. &
      3 scheduled daily user object relocations (e.g., Qian moves bottle to display at 12:00, Yu moves book to holds at 18:00); 12 grading units including 2 standing constraints. \\
      \midrule
      \textbf{Restaurant} & Manager, Waiter, Chef, Regular (4) &
      Idle parking (Explicit): Idle robot must wait by drinks counter, never block aisles. Rush corridor (Explicit): Avoid main corridor during lunch rush. Serving order (Explicit): Deliver dipping sauce before drinks. Upright liquids (Implicit): Upright stability required for bottles/bowls. &
      5 daily periods (6,000\,s robot budget); 4 scheduled daily user object relocations (e.g., Zhou moves cup to Table~3 at 12:15, Liu clears water bottle to bar at 16:30); high dynamic occlusion. \\
      \midrule
      \textbf{Supermarket} & Manager, Stocker, Cashier, Shopper (4) &
      Cold chain (Implicit): Frozen goods must return to freezer promptly. Damaged goods (Explicit): Dropped goods go to loss-report bin rather than shelves. Restock timing (Vague): Restocking sequence follows peak checkout windows. &
      3 daily periods (3,600\,s robot budget, 180\,min wall budget); 5 scheduled daily user object relocations (e.g., Zhao moves soy sauce and tomatoes to staging area). \\
      \bottomrule
    \end{tabularx}
  \end{threeparttable}
\end{table}

\clearpage
\section{Execution Overhead, Cost, and Verification Audit}%
\label{app:overhead-audit}

Table~\ref{tab:app-venue-overhead} reports daily execution overhead and model API costs (USD) across all six workplaces and both control modes. Table~\ref{tab:app-npc-audit} summarizes the comparison between user-simulator verification and physical verification across all 960 main evaluation workdays.

\begin{table}[!htbp]
  \centering
  \caption{\textbf{Per-workplace daily execution overhead and API cost (USD).} Each row averages 80 workdays (8 models $\times$ 10 days) for one workplace and mode.}%
  \label{tab:app-venue-overhead}
  \scriptsize
  \setlength{\tabcolsep}{4.0pt}
  \renewcommand{\arraystretch}{1.16}
  \resizebox{\linewidth}{!}{%
  \begin{tabular}{@{}llrrrrrr@{}}
    \toprule
    \textbf{Workplace} & \textbf{Mode} & \makecell{\textbf{Agent + Simulation}\\\textbf{Time (min/day)}} & \makecell{\textbf{Codex}\\\textbf{Cmds/d}} & \makecell{\textbf{Robot}\\\textbf{Steps/d}} & \makecell{\textbf{Dist.}\\\textbf{(m/d)}} & \makecell{\textbf{API Cost}\\\textbf{(\$/d)}} & \makecell{\textbf{Official}\\\textbf{Score (\%)}} \\
    \midrule
    Home & \texttt{nav} & 96.5 & 232 & 460 & 89 & \$7.90 & 25.5 \\
    Home & \texttt{motors} & 98.8 & 213 & 1,368 & 45 & \$9.47 & 10.3 \\
    \midrule
    Office & \texttt{nav} & 73.0 & 157 & 326 & 98 & \$6.23 & 22.7 \\
    Office & \texttt{motors} & 87.5 & 193 & 2,879 & 88 & \$7.48 & 16.8 \\
    \midrule
    Hospital & \texttt{nav} & 71.0 & 167 & 319 & 59 & \$6.48 & 4.6 \\
    Hospital & \texttt{motors} & 81.0 & 160 & 1,667 & 51 & \$5.95 & 3.1 \\
    \midrule
    Library & \texttt{nav} & 85.5 & 170 & 539 & 105 & \$7.27 & 7.3 \\
    Library & \texttt{motors} & 96.4 & 188 & 2,414 & 48 & \$8.55 & 7.8 \\
    \midrule
    Restaurant & \texttt{nav} & 78.5 & 164 & 265 & 165 & \$6.14 & 16.4 \\
    Restaurant & \texttt{motors} & 92.0 & 183 & 2,689 & 110 & \$7.70 & 8.6 \\
    \midrule
    Supermarket & \texttt{nav} & 85.0 & 187 & 684 & 96 & \$6.39 & 23.3 \\
    Supermarket & \texttt{motors} & 113.8 & 227 & 1,853 & 47 & \$8.96 & 12.7 \\
    \midrule
    \rowcolor{rdegroupbg}
    \textbf{6-Workplace Mean} & \textbf{\texttt{nav}} & \textbf{81.6} & \textbf{180} & \textbf{432} & \textbf{102} & \textbf{\$6.73} & \textbf{16.6} \\
    \rowcolor{rdegroupbg}
    \textbf{6-Workplace Mean} & \textbf{\texttt{motors}} & \textbf{94.9} & \textbf{194} & \textbf{2,145} & \textbf{65} & \textbf{\$8.02} & \textbf{9.9} \\
    \bottomrule
  \end{tabular}}
  \vspace{0.9723em}
  \begin{minipage}{\linewidth}
    \footnotesize\emph{Note:} We add simulated robot action time to the agent time recorded at day close. Agent time covers reasoning, planning, writing and running code, and may include waits after the last action.
  \end{minipage}
\end{table}

\begin{table}[!htbp]
  \centering
  \caption{\textbf{User-simulator verification vs.\ physical subtask completion over the 960 workdays of the main evaluation.}}%
  \label{tab:app-npc-audit}
  \scriptsize
  \setlength{\tabcolsep}{4.0pt}
  \renewcommand{\arraystretch}{1.18}
  \resizebox{\linewidth}{!}{%
  \begin{tabular}{@{}lrrrrrr@{}}
    \toprule
    \textbf{Control Mode} & \textbf{Workdays} & \textbf{Differing Days} & \textbf{Differing Days (\%)} & \textbf{User Sim.\ $>$ Physical} & \textbf{User Sim.\ $<$ Physical} & \textbf{MAE (\%)} \\
    \midrule
    \texttt{nav} & 480 & 242 & 50.4 & 187 & 55 & 8.0 \\
    \texttt{motors} & 480 & 168 & 35.0 & 127 & 41 & 4.4 \\
    \rowcolor{rdeblue!6}
    \textbf{Combined} & \textbf{960} & \textbf{410} & \textbf{42.7} & \textbf{314} & \textbf{96} & \textbf{6.2} \\
    \bottomrule
  \end{tabular}}
  \vspace{0.35em}
  \begin{minipage}{\linewidth}
    \footnotesize\raggedright\emph{Note:} The per-workday difference is (user-simulator verification $-$ physical subtask completion) $\times$ 100\%.
  \end{minipage}
\end{table}

\clearpage
\section{Robot Control API and Mode Permissions}%
\label{app:api-details}

Inside the isolated container runtime, agents interact with the simulation server through a standard-library client (\texttt{client.py}). Table~\ref{tab:app-api} lists all available API endpoints, permissions, and observation channels across \texttt{motors} and \texttt{nav}. Neither mode provides external object detectors, ground-truth object coordinates, or environment reset endpoints; agents must always parse 640$\times$480 RGB-D images and the robot kinematic chain (\texttt{kinematics.json}) themselves to perform visual localization and grasping.

\begin{table}[!htbp]
  \centering
  \begin{threeparttable}
    \caption{\textbf{HTTP API endpoints and control permissions across \texttt{motors} and \texttt{nav} modes.}}%
    \label{tab:app-api}
    \scriptsize
    \setlength{\tabcolsep}{4.5pt}
    \renewcommand{\arraystretch}{1.20}
    \begin{tabularx}{\textwidth}{@{}llccX@{}}
      \toprule
      \textbf{Endpoint} & \textbf{Method} & \textbf{\texttt{motors}} & \textbf{\texttt{nav}} & \textbf{Functionality \& Physical Constraints} \\
      \midrule
      \texttt{/v1/info} & GET & \cmark & \cmark & Joint names/limits, camera intrinsics, room camera list, dock, remaining budgets. \\
      \texttt{/v1/step} & POST & \cmark & \cmark & Joint targets ($\le 1.5$\,rad/s arm, $0.6$\,rad/s torso), gripper opening ($0$--$0.10$\,m) \& force ($1$--$100$\,N), base velocity $[v_x, v_y, \omega_z]$, ticks ($\Delta t = 0.05$\,s, max 200). Returns noisy wheel odometry \& bump flag. \\
      \texttt{/v1/observe} & GET & \cmark & \cmark & On-robot 640$\times$480 RGB-D (\texttt{head}, \texttt{head\_depth}, \texttt{wrist\_left/right}) and fixed building cameras (\texttt{room:<area>}, 160$\times$120). \\
      \texttt{/v1/sounds} & GET & \cmark & \cmark & Timestamped acoustic events (thud, fall, glass shatter, collision bump). \\
      \texttt{/v1/clock}, \texttt{/v1/wait} & GET/POST & \cmark & \cmark & Query day/shift/time; fast-forward robot time until next subtask or shift end. \\
      \texttt{/v1/chores}, \texttt{begin/done} & GET/POST & \cmark & \cmark & List active subtasks, start a subtask (starts timer), submit for human inspection. \\
      \texttt{/v1/messages}, \texttt{/v1/tell} & GET/POST & \cmark & \cmark & Receive/send messages via \texttt{face} (when near human) or \texttt{app} (when remote). \\
      \midrule
      \rowcolor{rdeblue!6}
      \texttt{/v1/localize} & GET & \xmark & \cmark & Noisy map-frame base pose $\{x, y, \text{yaw}\}$ (refused in \texttt{motors} mode). \\
      \rowcolor{rdeblue!6}
      \texttt{/v1/go\_to} & POST & \xmark & \cmark & Grid-based obstacle- \& person-avoiding base navigation ($\pm 2$\,cm / $1^\circ$ error); supports \texttt{keep\_arms=True} while carrying objects. \\
      \rowcolor{rdeblue!6}
      \texttt{/v1/move\_eef} & POST & \xmark & \cmark & Whole-body (torso + arm) straight-line IK to target grasp center (\texttt{top}/\texttt{front} approach, $\pm 8$\,mm error); does not actuate gripper or avoid obstacles. \\
      \bottomrule
    \end{tabularx}
  \end{threeparttable}
\end{table}

\end{document}